\documentclass[final,1p,times,numbers]{elsarticle}

\usepackage{amssymb}
\usepackage{amsmath}
\usepackage{xcolor}
\usepackage[table,xcdraw]{xcolor}
\usepackage{longtable}
\usepackage[inline]{enumitem}
\usepackage{booktabs}
\makeatletter
\def\@makefnmark{%
  \leavevmode
  \raise.9ex\hbox{\fontsize\sf@size\z@\normalfont\tiny\@thefnmark}}
\makeatother
\usepackage{array}
\usepackage{geometry}
\usepackage{graphicx}
\usepackage{multirow}
\usepackage{siunitx}
\usepackage[table]{xcolor}
\usepackage[inline]{enumitem}
\renewcommand{\arraystretch}{1.2}

\definecolor{grey}{rgb}{0.5,0.5,0.5}
\usepackage{lineno}
\usepackage{comment}
\usepackage[inline]{enumitem}
\usepackage[most]{tcolorbox}
\usepackage{xspace}
\definecolor{lightgray}{gray}{0.93}
\definecolor{secondarygray}{gray}{0.98}
\usepackage{pdflscape}
\usepackage{multirow}
\usepackage[table,xcdraw]{xcolor}
\usepackage{array}
\usepackage{tabularx}
\usepackage{makecell}
\usepackage{subfiles}
\usepackage[dvipsnames]{xcolor}
\renewcommand{\arraystretch}{1.5}
\newcolumntype{L}[1]{>{\raggedright\arraybackslash}p{#1}}
\newcolumntype{C}[1]{>{\centering\arraybackslash}p{#1}}
\usepackage{colortbl} 
\usepackage{svg}
\usepackage[colorlinks=true, citecolor=blue, linkcolor=black, urlcolor=blue]{hyperref}
\newcommand{\adil}[1]{\textcolor{purple}{Adil:~#1}}

\newcommand{\seqseq}{Seq2Seq\xspace}
\newcommand{\xgboost}{XGBoost\xspace}
\newcommand{\GXGB}{G-XGB\xspace}
\newcommand{\GED}{G-ED\xspace}
\newcommand{\MXGB}{M-XGB\xspace}
\newcommand{\MED}{M-ED\xspace}
\newcommand{\MBERT}{M-BERT\xspace}
\newcommand{\GBERT}{G-BERT\xspace}
\newcommand{\encoderdecoder}{Encoder-Decoder\xspace}
\newcommand{\best}[1]{\cellcolor{gray!20}#1}
\biboptions{numbers,sort&compress} 
\journal{Applied Energy}

\begin{document}
 
\begin{frontmatter}

\title{Spatiotemporal Heat Demand Analysis and Regional Transformer-Level Load Disaggregation for Heat Pumps: Case Study of Styria, Austria}

    
\author[1,2] {Adil Mukhtar\fnref{label2}}
\ead{adil.mukhtar@tuwien.ac.at}

\author[4] {Thomas Schneidergruber}
\ead{thomas.schneidergruber@plus.ac.at}

\author[4] {Florian Sebastian Kienhoefer}
\ead{floriansebastian.kienhoefer@plus.ac.at}

\author[3]{Felix C. A. Auer}
\ead{felix.auer@tugraz.at}

\author[3]{Thomas Klatzer}
\ead{thomas.klatzer@tugraz.at}

\author[4]{Johannes Scholz}
\ead{johannes.scholz@plus.ac.at}

\author[1,2]{Gerald Schweiger}
\ead{gerald.schweiger@tuwien.ac.at}

\affiliation[1]{organization={Vienna University of Technology, Center for Artificial Intelligence and Machine Learning}, city={Vienna}, country={Austria}}

\affiliation[2]{organization={Vienna University of Technology, Institute of Building and Industrial Construction}, city={Vienna}, country={Austria}}

\affiliation[3]{organization={
Institute of Electricity Economics and Energy Innovation, Graz University of Technology}, city={Graz}, country={Austria}}

\affiliation[4]{organization={
Department of Geoinformatics – Z\_GIS, Paris-Lodron University of Salzburg}, city={Salzburg}, country={Austria}}

\fntext[label2]{Corresponding Author}
\begin{abstract}

Heat pump systems are highly effective at recovering heat from diverse sources. Their economical use is imperative to reduce CO\(_2\) emissions while improving energy efficiency. For a country like Austria, complex Alpine topography and regional weather variability affect the timing and magnitude of heat pump demand. The simultaneous operation of heat pumps can increase peak loads, making the estimation of their electrical demand relevant to distribution grid planning and operation. However, direct measurement of individual heat pump loads at scale is limited by data privacy regulations and metering costs. Thus, this work addresses these limitations by developing a regional-scale framework for transformer-level heat pump load disaggregation in an Austrian province. First, a spatiotemporal analysis of more than 450,000 buildings is conducted to quantify regional variations in heating demand and energy efficiency across construction periods. This analysis establishes the basis for accounting for regional demand heterogeneity in the subsequent disaggregation task. Heat demand profiles are then simulated using \emph{demandlib} and converted into heat pump electrical load profiles using corresponding coefficient of performance (COP) values. The simulated profiles serve as target sequences for supervised learning from hourly transformer-level net loads and auxiliary features. A multi-level Mixture of Clustered Experts (\emph{MoCE}) framework is proposed to account for regional and temporal demand variability. XGBoost, LSTM-based Encoder--Decoder, and adapted BERT4NILM experts are evaluated across 14 regional clusters comprising 36 transformers and compared against their globally trained counterparts using forward-chaining cross-validation. \emph{MoCE}-based architectures achieve or share the lowest MAE and RMSE in 13 of the 14 clusters while consistently capturing regional heating demand variability, including in regions where global models exhibit limited predictive performance. The results indicate that \emph{MoCE} improves the estimation of heat pump electrical demand from aggregated transformer-level net loads across different learning architectures.

\end{abstract}


\end{frontmatter}





\section{Introduction}
\label{sec:introduction}

Global climate changes have made many countries realize the urgency to reduce their reliance on fossil fuels for energy generation and reduce carbon emissions.~This collective realization culminated in the Paris Agreement~\cite{falkner2016paris}, through which countries committed to a restructuring of their energy infrastructures to support eco-friendly devices. Hence, heat pump systems have emerged as one of the most effective electrified solutions to decarbonizing the heating sector~\cite{chua2010advances}. Austria's heating-dominated climate, aging building stock, and growing heat pump market provide a basis for studying the electrification of heating and its implications for electricity distribution networks. According to the European Commission's Joint Research Centre~\cite{JRC2024AustriaHeatPump,JRC2026AustriaHeatPump}, Austria's installed heat pump stock increased from approximately 430,000 units in 2022 to 531,727 units in 2024, corresponding to a growth of 23.7\%. Heat pumps accounted for 49\% of combined heat pump and boiler sales in 2023, while approximately 970,000 households continued to rely on gas boilers, indicating considerable scope for further heating electrification. 

However, increasing heat pump adoption poses challenges for electricity distribution networks such as higher peak demand, transformer overloading, and voltage deviations~\cite{love2017addition,damianakis2023assessing,damianakis2025grid}. These challenges are particularly relevant in Austria where heating degree days exceed the EU average by approximately 13\% and air-to-water systems constitute the predominant heat pump technology~\cite{JRC2026AustriaHeatPump}. Low outdoor temperatures can lead to simultaneous heat pump operation across geographically proximate buildings, increasing peak demand within local distribution networks~\cite{haupt2026assessing}. The thermal inertia of buildings and the storage capacity of heating systems allow part of this electrical demand to be shifted through demand-side management (DSM). Scenario-based investigations in Austria estimate that approximately 194 GWh of annual heat pump electricity consumption could be shifted in time by 2030~\cite{schoniger2024potential}. Identifying opportunities for such load shifting requires reliable information on the magnitude and temporal distribution of heat pump electricity consumption~\cite{massidda2026beyond}. Monitoring heat pump loads is therefore necessary for assessing their contribution to peak demand and their potential for flexible operation.

DSM has increasingly extended beyond conventional energy conservation and industrial load control towards the coordinated operation of distributed residential and commercial loads, including heat pumps and electric vehicles~\cite{koolen2023flexibility,di2020analysis}. However, monitoring individual devices at scale remains limited by submetering costs and household data privacy. Load disaggregation provides an alternative by estimating load components from aggregated electricity measurements without dedicated device-level metering. Much of the existing literature on non-intrusive load monitoring (NILM) relies on household-level benchmarks such as UK-DALE, REDD, and AMPds~\cite{kelly2015neural,lien2023advances}, where appliance-specific consumption is estimated from the aggregated electricity demand of individual households. At the transformer level, the measured signal comprises the combined consumption of numerous buildings and electrical devices, making device level signatures more difficult to identify. Further, regional differences in building-stock composition, construction standards across historical periods, and local climatic conditions influence building heating requirements and, consequently, heat pump electrical demand across transformer service territories. A regional-scale spatiotemporal analysis helps characterize these differences, informs the generation of representative heat pump load profiles, and provides basis for geographical and temporal specialization in load disaggregation models. Therefore, in this study, we address the aforementioned challenges and conduct regional scale analysis for the Styria region in Austria with the following methodological and empirical contributions:

\begin{enumerate}
    \item A regional-scale spatiotemporal analysis of Styria's building stock is conducted to quantify changes in heating demand, energy efficiency, building typologies, and heating technology adoption across construction periods and geographical regions. The analysis identifies structural and geographical sources of heating demand heterogeneity that inform the subsequent load simulation and disaggregation methodology.

    \item A multi-scale data harmonization and simulation framework is developed to account for the limited availability of heat pump submetering data. Building-level thermal demand profiles are generated using the BDEW-based methodology implemented in \emph{demandlib}~\cite{krien_uwe_2025_15181364}, converted into electrical load profiles using temperature-dependent coefficients of performance (COPs)~\cite{ruhnau2019time}, and spatially aggregated at the transformer level. The resulting simulated electrical load profiles serve as targets for supervised load disaggregation.

    \item A \emph{Mixture of Cluster Experts} (MoCE) learning framework is proposed for regional-scale heat pump load disaggregation. Geographical and temporal clustering is used to partition the transformers into subsets with distinct demand characteristics, for which specialized machine learning models are trained. The framework is evaluated against globally trained models and established NILM architectures to assess whether spatiotemporal grouping improves heat pump load estimation from aggregated transformer-level net load measurements.
\end{enumerate}

The remainder of this paper is organized as follows. First, Section~\ref{sec:related-work} provides an overview of existing regional spatio-temporal studies while also discussing machine learning-based load disaggregation methods put forward by researchers. Subsequently, Section~\ref{sec:regional-data-context} provides a detailed description of the heterogeneous data sources followed by Section~\ref{sec:thermal-spatial-metric-analysis} which provides a data-driven metric analysis of regional thermal energy trends and efficiency. Section~\ref{sec:data-harmonization-sim-framework} details the data harmonization process and the simulation framework to generate aggregated heat pump energy load profiles. Section~\ref{sec:load-disaggregation-moce} defines the load disaggregation problem together with the details on proposed Mixture of Clustered Experts (\emph{MoCE}) learning framework for transformer-level load disaggregation. Finally, we present the heat pump simulation outcomes, disaggregation performance and results in Section~\ref{sec:results-and-findings}, and conclude the paper in Section~\ref{sec:discussion} with a discussion on key takeaways, broader implications, and limitations.

\section{Related Work}
\label{sec:related-work}
Non-intrusive load monitoring (NILM), as proposed by George W. Hart~\cite{hart1992nonintrusive}, is a technique used to determine the energy consumption of individual appliances by monitoring the electrical circuit at a single central point, such as the interface to the power source. It is called non-intrusive because it does not require installing individual sensors, submetering, or interior wiring for each appliance on the consumer's property. This whole methodology is based on the switch continuity principle which states that in any very small time interval, it is highly likely that only one appliance is changing state. The methodology works by analyzing the total electrical load at a single central point to detect unique power state changes (signatures), which are then clustered and paired to build models that continuously track the on/off states and energy consumption of individual appliances. Modern NILM approaches have evolved beyond this foundational principle, branching into \emph{event-based} and \emph{eventless} frameworks~\cite{dash2022electric}. Broadly, event-based approach relies on detecting distinct changes in the electrical signal and mapping them to specific appliances, whereas, eventless approaches eliminates the need to detect distinct ``on" or ``off" events and instead evaluates continuous streams of data. The methodological objective of this study aligns with the eventless paradigm as it identifies continuous heat pump electrical load profiles rather than identifying activation points in time of these devices. A notable limitation in the current literature is that most methodologies evaluation rely on small scale residential datasets such as UK-DALE~\cite{kelly2015uk}, AMPds~\cite{makonin2016electricity}, REDD~\cite{kolter2011redd}, BLUED~\cite{filip2011blued}, REFIT~\cite{murray2017electrical} which often lack the scale and operation diversity required to evaluate real-world applicability. 

Machine learning-based load disaggregation has also become popular across diverse application domains, including building space conditioning systems~\cite{najafi2020machine, lien2023advances}, industrial and residential sectors~\cite{martins2018application, curcio2026load}, substation-level disaggregation~\cite{gao2024toward, franco2023aggregated, lin2022energy, toro2023net}, and technologies such as electric vehicles, rooftop photovoltaics, and domestic appliances~\cite{zhang2023novel} and more~\cite{silva2024review, rafiq2024review}. For instance, genetic algorithm-driven optimization framework along with Extra Tree Regressor (a machine learning approach) is adapted to disaggregate air-conditioning (AC) loads using only hourly smart meter and localized weather data~\cite{najafi2020machine}. Using a dataset from Pecan Street Inc. comprising 192 residential buildings in Austin, Texas, a pool of features is select that includes calendar-based metrics, lagged operational variables, temporal statistics, pattern-based indicators, and regression models tracking building thermal behavior. 

A comprehensive review done in this study~\cite{lien2023advances} highlights that while deep supervised learning outperforms traditional shallow algorithms for space heating technologies, a significant research gap remains regarding low-resolution, hourly datasets. The study emphasizes the critical necessity of studies on heating technologies and engineering features rooted deeply in building physics and heating devices, specifically incorporating seasonal indicators and outdoor temperature to capture multi-state heating demands without invasive sub-metering. Following this direction, this work addresses this critical gap on a regional scale compared to studies that rely on small residential blocks or appliances datasets. 

In the context of load disaggregation in industrial heavy machinery,~\cite{martins2018application} introduced an active power dataset from a Brazilian poultry feed factory to monitor large horizontal electric motors. To isolate individual machine profiles from a central substation transformer meter, the authors proposed WaveNILM, a deep learning generative model that adapts Google DeepMind's WaveNet framework utilizing dilated causal convolutions and residual connections. Operating over a three-state finite machine model (OFF, NO LOAD ON, FULL LOAD ON), the pipeline was evaluated on a 15\% blind test set against traditional Factorial Hidden Markov Models (FHMM). The custom WaveNILM architecture consistently outperformed the baseline FHMM, significantly reducing normalized disaggregation errors and improving state-classification accuracy, with F1 scores exceeding 95\% for target machinery. Ultimately, while largest-ratio loads like milling machines disaggregated with high precision even with limited data, the smallest measured motors, such as double-pole contactors, yielded the lowest relative accuracies. 

To identify consumption behavior of both thermal and electrical loads,~\cite{curcio2026load} proposed a load disaggregation framework that utilizes Multilayer Perceptron (MLP) and an Autoencoder techniques. Both models used the total hourly aggregate consumption alongside specific temporal features to predict the individual hourly loads of the 14 appliances. Similar to our work, i.e., to address the lack of historical sub-metered data, a comprehensive synthetic dataset is generated through combining real aggregated smart-meter data from a local Spanish substation with demographic data, weather variables, and probabilistic energy usage profiles (from national databases like IDAE) to simulate realistic appliance behaviors. 

To the best of our knowledge, load disaggregation at both the transformer and secondary substation levels remains scarce; however, a few studies have introduced imperative methodologies to address this specific area. Load disaggregation performed on the household level is prone to less aggregation noise from multiple devices and is therefore highly effective, it remains extremely challenging at the substation level due to increased load complexity and aggregate stochasticity. To address this limitation, much like the aim of this study,~\cite{gao2024toward} proposed a novel contrastive sequence-to-point learning algorithm specifically engineered to fill the research gap in area-scale flexible load monitoring. To evaluate the approach, the study utilized the public Pecan Street dataset, aggregating low-frequency, 1-minute resolution electricity data from 25 homes in Austin, Texas, for a full year, alongside 25 homes in New York for six months, effectively simulating a small-scale regional microgrid. Similarly,~\cite{franco2023aggregated} proposed a model-based clustering approach that groups substations (transformers) on the similarity of their consumers' typical curves and covariance structures. 
In another work,~\cite{toro2023net} proposed a non-intrusive methodology to estimate the unknown embedded capacity of distributed photovoltaic (PV) generation connected to low-voltage networks. The method explicitly targets scenarios where grid operators lack knowledge of small-scale or self-consumption solar connections because they did not track licensed additions or because national grid frameworks did not require licensing. 

A common limitation across the reviewed literature, whether methodologies designed at the appliance, household, or substation level, is the prevalent reliance on small-scale datasets and highly constrained feature spaces.~This restricted data diversity is particularly acute in macro-level frameworks; even among the substation-level load disaggregation studies discussed, validation is typically restricted to only 10 or 12 transformer stations. Furthermore, as highlighted by Lien et al.~\cite{lien2023advances}, scarcity of research exists regarding the disaggregation of heating technologies tailored for cold climates. Consequently, contemporary models offer limited insights into how building physics and dynamic thermal characteristics interact with learning capacities of machine learning models. 

\section{Regional Data Context \& Heterogeneous Sources}
\label{sec:regional-data-context}

Four data sources (Table~\ref{tab:data-sources}) were acquired for the Styria region with spatio-teomporal characteristics. These data sources contain a variety of information related to building typologies, thermal characteristics, grid net load, and meteorological information. Despite the inherent heterogeneity of these dataset, their shared geospatial attributes allowed us to spatially join them together (Section~\ref{sec:data-harmonization-sim-framework}). 

\begin{table}[htbp]
    \centering
    \small
    \caption{Overview of Data Sources, Identifiers, and Descriptions}
    \label{tab:data-sources}
    \begin{tabularx}{\textwidth}{l l X}
        \toprule
        \textbf{Data Source} & \textbf{ID} & \textbf{Description} \\
        \hline
        \midrule
        \emph{Building Stocks} & \emph{B} & Provides building stock information related to morphological and thermal characteristics \\
        \emph{Transformers Load Profiles} & \emph{T} &  Provides transformers net load measurements\\
        \emph{Customer Structure} & \emph{C} & Shares information on per transformer customer structure profiles (i.e., SLPs) along with annual demand\\
        \emph{Meteorological Indicator} & \emph{W} & Localized weather related information \\
        \bottomrule
    \end{tabularx}
\end{table}

\subsection{Building Stocks}
\label{subsec:building-stock-desc}
\begin{figure}[htbp]
    \centering
    \includegraphics[width=0.5\textwidth, trim={1cm 1cm 1cm 1cm}, clip]{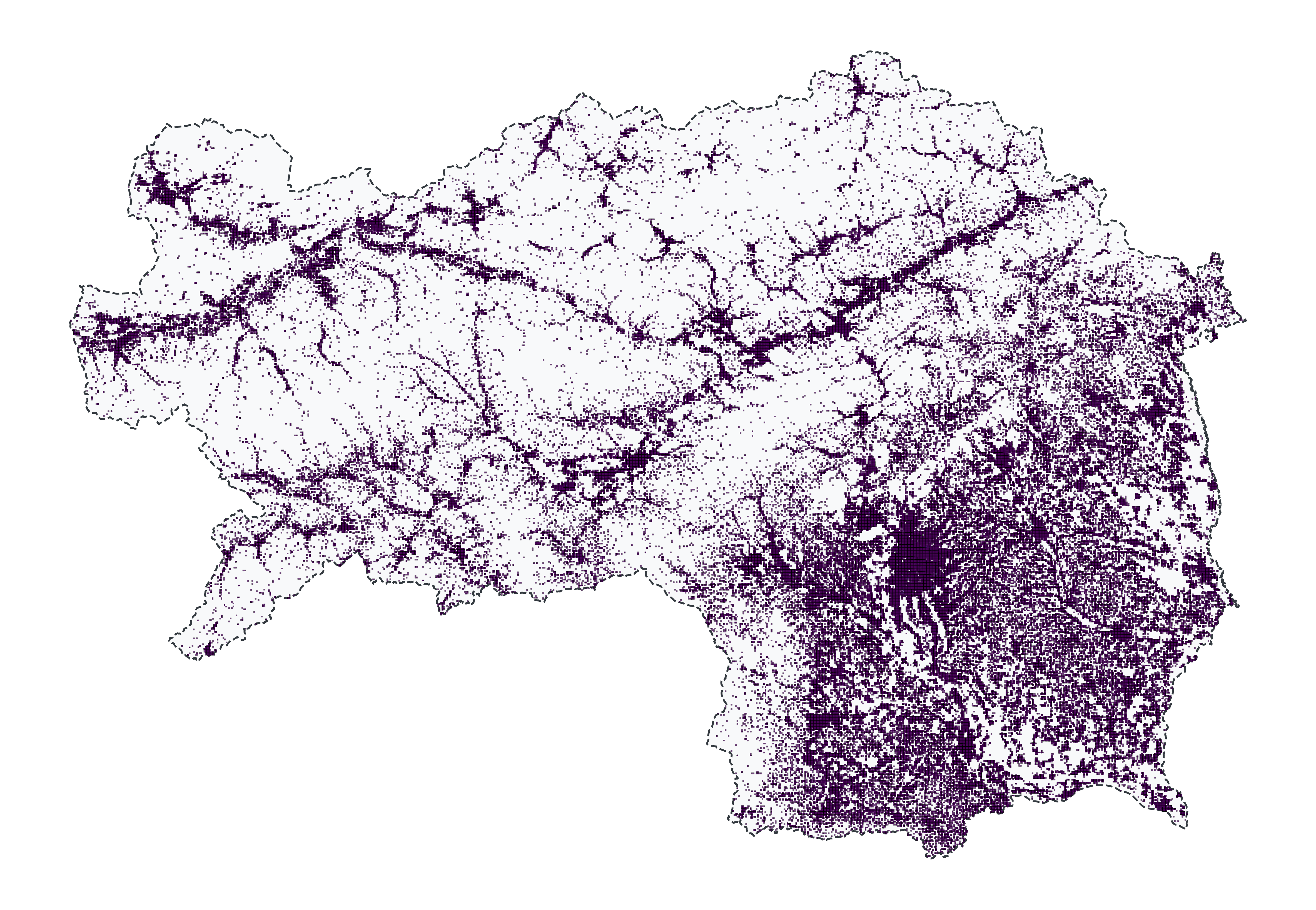}
    \caption{Building Stocks Spatial Distribution}
    \label{fig:buildings-stocks-spatial-distribution}
\end{figure} 
The building dataset ($B$) comprises 459,036 individual entries, containing attributes such as primary and secondary usage types, morphological characteristics, and physical dimensions. Furthermore, it contains information on energy systems, performance, and demand profiles, all of which were recorded during the year 2025 observation period. Table~\ref{tab:building-dataset-desc} lists the categories and variables along with their description.
\begin{longtable}{lll}
\caption{Description of Building and Energy Variables} 
\label{tab:building-dataset-desc}\\
\toprule
\textbf{Category} & \textbf{Variable} & \textbf{Description} \\
\hline
\midrule

\multirow{8}{*}{\textbf{General Information}} & id & Unique identifier for the building \\
 & main\_use & Primary usage type of the building\\
 & number\_usages & Number of different usages within the building \\
 & usages & List or types of usages \\
 & construction\_period & Period of construction \\
 & construction\_year & Specific year of construction \\
 & renovation\_year & Year of the last renovation \\
 & renovated & Renovation status/indicator \\
\midrule
\multirow{11}{*}{\textbf{Physical \& Geometry}} & fl\_m2 & Floor area in square meters ($m^2$) \\
 & fh\_m & Building height in meters ($m$) \\
 & v\_m3 & Building volume in cubic meters ($m^3$) \\
 & df\_m2 & Roof area in square meters ($m^2$) \\
 & af\_m2 & External wall area in square meters ($m^2$) \\
 & hf\_m2 & Building envelope area ($m^2$) \\
 & geschosse & Number of floors \\
 & av & Surface-to-volume ratio (A/V-ratio) \\
 & komp & Compactness of the building \\
 & bgf\_m2 & Gross floor area in square meters ($m^2$) \\
 & bgf\_beheiz & Heated gross floor area in square meters ($m^2$) \\
 & geometry & Polygons\\
\midrule
\multirow{19}{*}{\textbf{Energy Sources \& Demand}} & et\_1 & Energy carrier type 1 (e.g., gas, oil, district heating) \\
 & et\_2 & Energy carrier type 2 \\
 & et\_3 & Energy carrier type 3 \\
 & hs\_1 & Heating system type 1 (e.g., boiler, space heater, heat pump) \\
 & hs\_2 & Heating system type 2 \\
 & hs\_3 & Heating system type 3 \\
 & s\_heb\_del\_kwhm2a & Specific delivered heating energy demand [$kWh/m^2a$] \\
 & heb\_del\_mwha & Delivered heating energy demand [$MWh/a$] \\
 & heb\_del\_rw\_mwha & Delivered heating energy demand for space heating [$MWh/a$] \\
 & heb\_del\_brw\_mwha & Delivered heating energy demand for domestic hot water [$MWh/a$]\\
 & s\_heb\_kwhm2a & Specific heating energy demand, climate-adjusted [$kWh/m^2a$] \\
 & heb\_mwha & Heating energy demand, climate-adjusted [$MWh/a$] \\
 & heb\_ref\_mwha & Heating energy demand, reference climate [$MWh/a$] \\
 & s\_peb\_kwhm2a & Specific primary energy demand for heating [$kWh/m^2a$] \\
 & peb\_mwha & Primary energy demand for heat [$MWh/a$] \\
 & co2e\_kga & $CO_2$ emissions [$kgCO_2e/a$] \\
 & s\_hl\_wm2 & Specific heating load [$W/m^2$] \\
 & hl\_kw & Heating load [$kW$] \\
\bottomrule
\end{longtable}

General building information is presented by eight distinct variables (\emph{id, main\_use, number\_usages, usages, construction\_period, construction\_year, renovation\_year, renovated}) which exhibit various typologies. The primary usage of the building represented by the \emph{main\_use} variable, which includes eighteen distinct categories ranging from residential (e.g., Single-family and Multi-family houses) to specialized institutional and industrial uses (e.g., Healthcare, Education, and Production). To capture the operational and occupancy type variance of the building stock, the \emph{usages} variable records secondary multi-label classifications, thereby identifying mixed-use. This is particularly relevant for large-scale structures or historical units in \emph{city centers}, where a single building may simultaneously support residential units (e.g., small family houses) alongside commercial units such as retail and services. These variables are supplemented by temporal indicators that record construction periods and renovation history to support a longitudinal analysis of the regional building infrastructure. 

The geometric and physical structure of the building stock is captured through 12 variables (\emph{fl\_m2, fh\_m, v\_m3, df\_m2, af\_m2, hf\_m2, geschosse, av, komp, bgf\_m2, bgf\_beheiz, geometry}). These variables represent the morphological characteristics and spatial dimensions of the building envelope along with the buildings proximal locations represented by the polygon shown in Figure~\ref{fig:buildings-stocks-spatial-distribution}. Finally, in this dataset, energy related variables characterize the energy supply and thermal demand through 18 distinct attributes (\emph{et\_1, et\_2, et\_3, hs\_1, hs\_2, hs\_3, s\_heb\_del\_kwhm2a, heb\_del\_mwha, heb\_del\_rw\_mwha, heb\_del\_brw\_mwha, s\_heb\_kwhm2a, heb\_mwha, heb\_ref\_mwha, s\_peb\_kwhm2a, peb\_mwha, co2e\_kga, s\_hl\_wm2, hl\_kw}). While the categorical indices \emph{et\_*} and \emph{hs\_*} identify the specific energy carriers and heating technologies employed, the remaining continuous variables quantify delivered energy, primary energy demand, and localized heating loads.~These variables offer breakdown of the building stock’s thermal requirements, distinguishing between space heating and domestic hot water consumption. 

\subsection{Transformers Load Profiles \& Customer Structure}
\label{subsec:transformer-dataset-desc}
\begin{figure}[htbp]
    \centering
    \includegraphics[width=0.5\textwidth, trim={1cm 1cm 1cm 1cm}, clip]{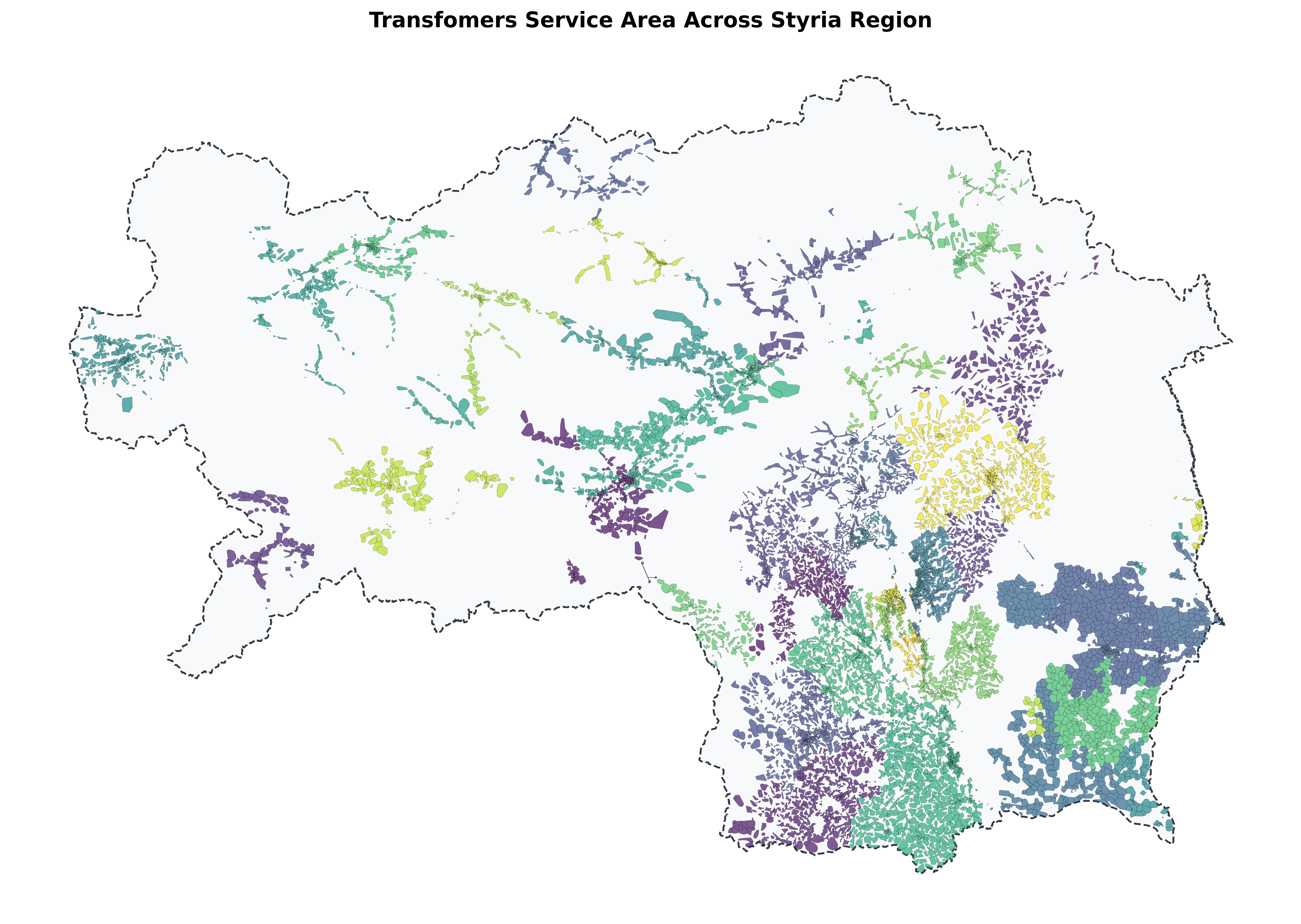}
    
    \caption{DSO transformer service areas across Styria}
    \label{fig:service-area-transfomers}
\end{figure}

The transformer dataset ($T$) was obtained from a regional Distribution System Operator (DSO) in Styria, comprising 196 transformers net load sequences. Each sequence represents the net load values in Megawatt (MW) sampled every 15-minutes. However, the service area polygons are provided for only 77 unique transfomers. Each transformer is represented by a multipolygon defining its service area at the regional level. These polygons are generally contiguous representing distinct topological boundaries that delineate the service territories of individual transformers. To guide the eye, Figure~\ref{fig:service-area-transfomers} shows the spatial delineation of the region based on transformer service areas.
The spatial distribution of transformer service areas shows the underlying patterns of Styria, with the highest concentration of distinct clusters located in the densely populated southeastern areas like Graz. In contrast, the northern and western alpine regions show more dispersed and extended service areas. This visualization shows that the 77 transformer stations are partitioned to handle varying load densities, ranging from high-resolution urban grids to sparse rural supply networks. 

Along with these load profiles, the customer base, a.k.a., \emph{Customer Structure} ($C$) for the transformers was acquired to gain more insight into energy distribution. This structure characterizes distribution across the service stations containing standard load profiles (SLPs) including residential, industrial, and commercial sectors and more. While the load time series spans from 2023 through late November 2024, the customer structure dataset is limited to 2023. A stationarity assumption is considered to the customer base, meaning the absence of extreme structural changes in 2024. Hence, under this assumption, the customer structure from 2023 is adapted for the year 2024. The standard load profiles along with description are provided in Table~\ref{tab:dso-load-profiles-desc}. 
\begin{table}[htbp]
    \centering
    \small
    \caption{Standardized Load Profiles and Classifications for the Styrian Grid.}
    \label{tab:dso-load-profiles-desc}
    \begin{tabularx}{\textwidth}{l X}
        \toprule
        \textbf{Load Profile} & \textbf{Description} \\
        \midrule
        \hline
        \emph{H0} & Household: Standardized profile for residential consumers. \\
        \emph{G0--G6} & Commercial: Profiles for various commercial types. \\
        \emph{L0--L2} & Agriculture: Specific profiles for farming operations. \\
        \emph{E0} & Small Feed-in: Hydropower, wind, biogas, and biomass generators. \\
        \emph{E1} & Photovoltaic: Specific generation profile for PV systems. \\
        \emph{ULA} & Hot water storage without daytime recharging. \\
        \emph{ULB} & Hot water storage with daytime recharging. \\
        \emph{ULC} & Night storage heating without daytime recharging. \\
        \emph{ULD} & Night storage heating with daytime recharging. \\
        \emph{ULE} & Mixed systems (Heating + Hot water) without daytime recharging. \\
        \emph{ULF} & Mixed systems (Heating + Hot water) with daytime recharging. \\
        \emph{HA} & Combined Household and Hot Water. \\
        \emph{HF} & Combined Household and Storage Heating. \\
        \emph{G7} & Telecommunications: Specific profile for mobile phone base stations. \\
        \emph{B1} & Public Infrastructure: Profiles for public street lighting.\\
        \bottomrule
    \end{tabularx}
\end{table}
Across the transformer service areas, a set of SLPs is utilized to characterize consumer behavior. While residential demand is consolidated under a single household profile (\emph{H0}), commercial (\emph{G0--G7}) and agricultural (\emph{L0--L2}) demands are further classified into various typologies to reflect specific operational requirements. Renewable energy integration is further accounted through small-scale feed-in profiles (\emph{E0}) and dedicated photovoltaic generation (\emph{E1}). Additionally, the dataset includes specialized thermal loads through switchable profiles for hot water storage (\emph{ULA, ULB}) and night storage heating (\emph{ULC--ULF}), which are critical for modeling peak-load shifts. Public infrastructure and telecommunications are also isolated via specific profiles for street lighting (\emph{B1}) and base stations (\emph{G7}). 

\begin{figure}[htbp]
    \centering
    \includegraphics[width=1\textwidth, trim={0cm 0cm 0cm 0cm}, clip]{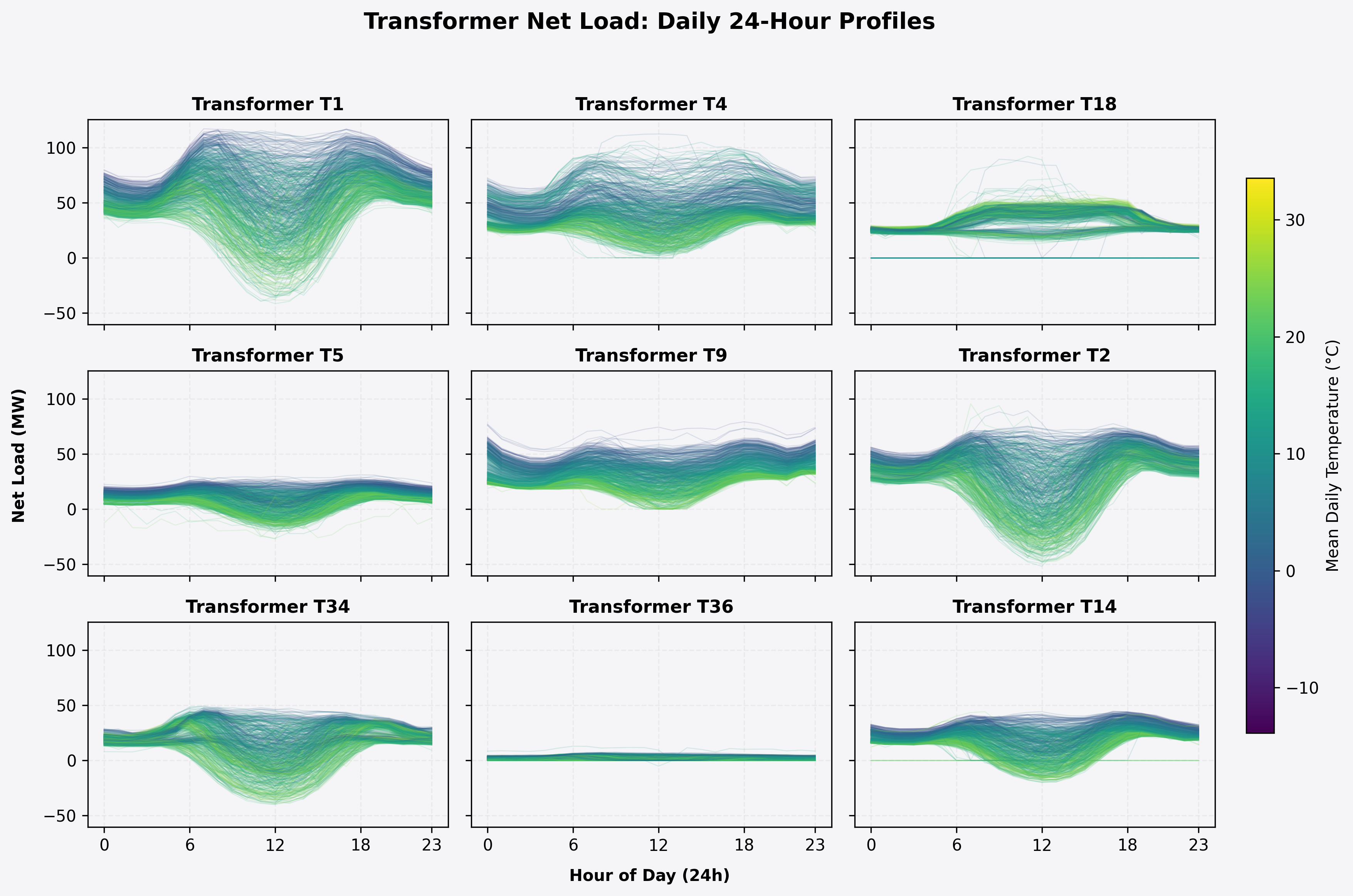}
    
    \caption{Daily 24-hour electrical net load profiles of randomly sampled transformers. Line colors represent the mean daily temperature, ranging from cold (blue/dark) to warm (yellow/bright).}
    \label{fig:transformers-24hour-profile}
\end{figure} 

\subsection{Meteorological Indicator - T2m}
The meteorological curtain ($W$) over the Stryia region, provides a continuous spatio-temporal overlay of environmental conditions across the Styria region. This dataset primarily consists of hourly 2-meter air temperature (T2m) indicator, specifically curated to match the temporal resolution and dataset $T$ timeline. The alignment of the meteorological curtain with the transformer load profiles is methodologically essential to ensure temporal concurrency. This allowed us to setup a detailed assessment of the thermal sensitivity of the grid, minimizing artifacts during the feature engineering phase and ensuring the relationship between ambient temperature and power demand. 
Figure~\ref{fig:transformers-24hour-profile} illustrates the daily 24-hour net load profiles for a representative sample of transformer stations, with daily mean temperature overlaid. Temperature variations strongly influence overall load dynamics across most stations. Notably, Transformer \emph{T36} exhibits negligible variance and near-zero load, which can be attributed to maintenance shutdowns, demand redirection to neighboring transformers, or installation in an isolated region characterized by low base SLPs.

In the following, we first present the insights gained from the spatiotemporal analysis of heating demand and building-stock characteristics across Styria before introducing the proposed \emph{MoCE}-based disaggregation framework. This analysis provides a basis for understanding regional demand heterogeneity and establishing the rationale for \emph{MoCE} learning.

\section{Thermal Spatial Metric Analysis - Styria, Austria}
\label{sec:thermal-spatial-metric-analysis}

We now present the spatiotemporal analysis of specific heating demand ($s\_heb\_kwhm2a$) across Styria’s building stock. By cross-examining building age cohorts against geographic footprints and district-level typologies, the analysis tracks how localized historical variances have transitioned into modern profiles. The following subsections detail the data preprocessing workflow, temporal distribution shifts, cohort structural composition, and macro-regional spatial patterns.

\subsection{Data Preprocessing and Filtering Workflow}

\begin{figure}[]
    \centering
    \includegraphics[width=0.85\linewidth]{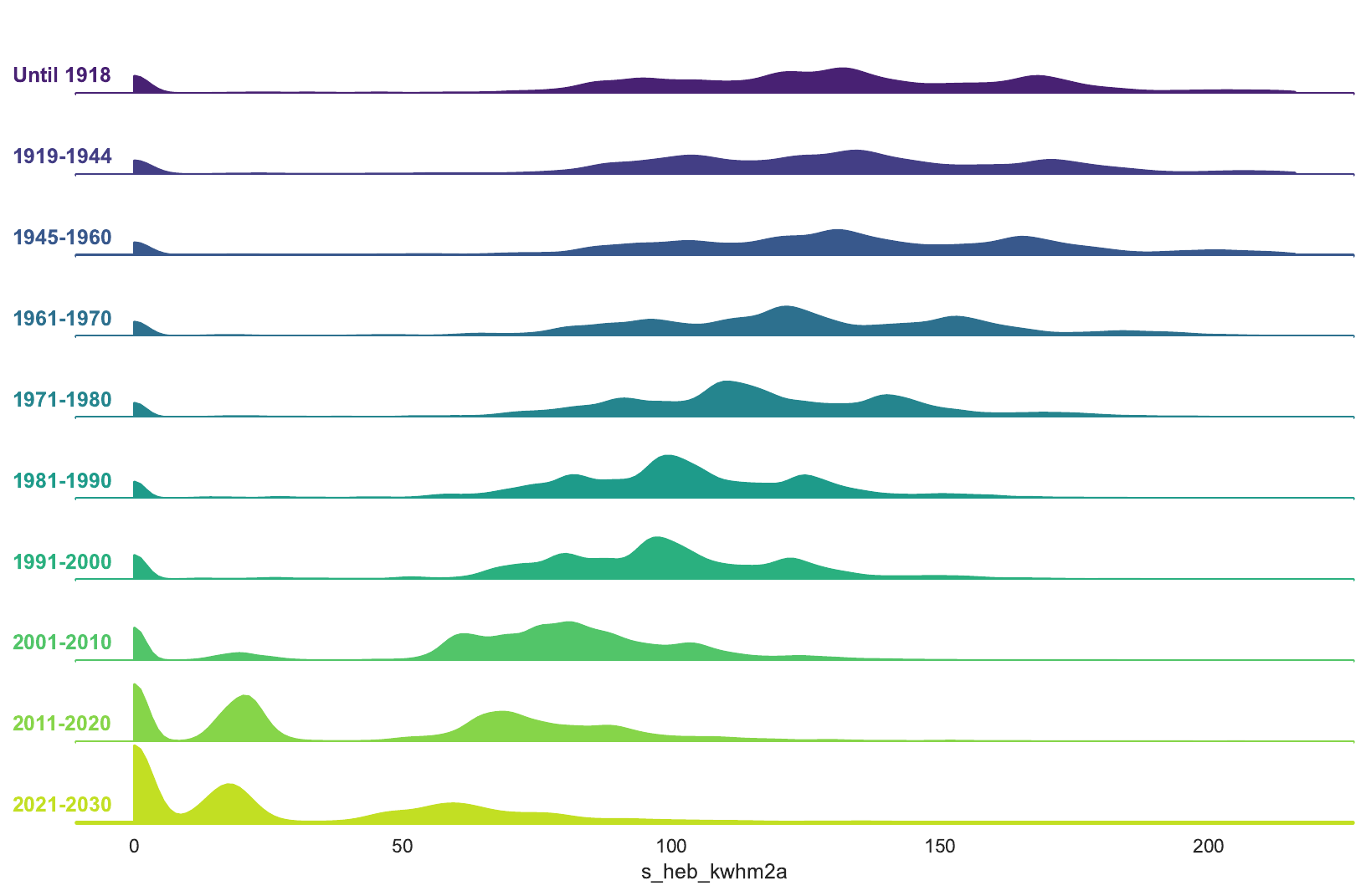}
    \caption{Figure illustrating the temporal shift in Styrian specific heating demand ($s\_heb\_kwhm2a$) across successive construction age periods, bounded between the $1^{\text{st}}$ and $99^{\text{th}}$ percentiles to remove data logging anomalies and extreme outliers. Curves represent normalized kernel density estimations (KDE, \texttt{bw\_adjust} = 0.5) mapped to a chronological color gradient.}
    \label{fig:shift_of_s_heb_per_bauperiode}
\end{figure}

To establish a baseline for the long-term structural transformation of Styria's building stock, the global distribution of specific heating demand ($s\_heb\_kwhm2a$) was tracked across successive construction eras (Figure~\ref{fig:shift_of_s_heb_per_bauperiode}). Starting from an initial raw dataset encompassing $459,036$ initial data points (individual buildings) aggregated across a uniform $250\text{ m} \times 250\text{ m}$ geographic grid, a data-cleaning protocol was implemented to ensure structural representation. First, records containing missing or unclassified temporal markers designated as \texttt{"oInfo"} were omitted, removing $81,390$ incomplete entries. Subsequently, the remaining dataset was filtered using a two-sided quantile trim with exogenous bounds set at the $1^{\text{st}}$ and $99^{\text{th}}$ percentiles. This clipping eliminated an additional $3,609$ entries, pruning extreme high-end outliers (e.g., non-representative industrial architectures or data logging errors) as well as non-physical low-end artifacts near $0\text{ kWh/m}^2\text{a}$ stemming from missing values. Ultimately, this data-filtering workflow reduced the sample to a core of $374,037$ datapoints. Because these records are provided with pre-assigned spatial grid identifiers to comply with federal data anonymization protocols, multiple building entries can share an identical coordinate footprint. When condensed to unique geographic spatial footprints, these records populate a total network of 63,346 active 250 m × 250 m cells analyzed in the subsequent spatial metrics.

\subsection{Temporal Evolution of Specific Heating Demand}

The temporal evolution reveals a shift in building energy performance, see Figure~\ref{fig:shift_of_s_heb_per_bauperiode}. Pre-1980 construction cohorts display broad, flattened density curves with elevated median positions, reflecting a heterogeneous, uninsulated historical building stock. Following the implementation of legislative thermal efficiency standards in the late 1980s and 1990s, the profiles underwent a leftward contraction. The peak at the median becomes more pronounced, and the right tail of the distribution shrinks. 

For the post-2000 cohorts, the distribution transitions into a tri-modal profile rather than a smooth low-energy continuum (Figure \ref{fig:shift_of_s_heb_per_bauperiode}). This is characterized by an initial, sharp peak situated directly at 0 kWh/m2a, a dominant efficiency peak emerging around 20 kWh/m2a, and a secondary, broader peak between 40 and 100 kWh/m2a. This low-energy peak tracks the market penetration of low-energy housing guidelines and passive house building mandates. Despite a residual tail variance, the multi-decade downward shift in energy demand provides empirical validation of building code modernization at the provincial scale.

\subsection{Structural Stratification of Recent Cohorts (2011–2030)}

To better understand the structural composition of recent construction cohorts, an analysis was conducted on the final two periods (2011–2020 and 2021–2030). Based on the distribution characteristics observed in Figure~\ref{fig:shift_of_s_heb_per_bauperiode}, the sample was stratified at a threshold of $40\text{ kWh/m}^2\text{a}$. The resulting composition of main building usage categories and heating system types for both sub-samples is detailed in Table~\ref{tab:cohort_breakdown}.

\begin{table}[]
\centering
\footnotesize 
\caption{Structural Breakdown of 2011–2030 Cohorts Stratified at $40\text{ kWh/m}^2\text{a}$}
\label{tab:cohort_breakdown}
\setlength{\tabcolsep}{4pt} 
\begin{tabular}{lc|lc}
\toprule
\multicolumn{2}{c}{\textbf{Low-Demand Sample ($\le 40\text{ kWh/m}^2\text{a}$, $N = 16,258$)}} & \multicolumn{2}{c}{\textbf{High-Demand Sample ($> 40\text{ kWh/m}^2\text{a}$, $N = 16,354$)}} \\
\midrule
\textbf{Classification Characteristic} & \textbf{\%} & \textbf{Classification Characteristic} & \textbf{\%} \\
\midrule
\textbf{Main Usage:} Unconditioned Special Use & 42.6 & \textbf{Main Usage:} Single-Family Houses & 44.6 \\
\quad Single-Family Houses                      & 34.6 & \quad Small Multi-Family Houses          & 26.0 \\
\quad Small Multi-Family Houses                 & 15.1 & \quad Large Multi-Family Houses          & 11.5 \\
\midrule
\textbf{Heating Type:} No Heating              & 34.9 & \textbf{Heating Type:} District Heating  & 30.3 \\
\quad Air-Source Heat Pump                      & 30.7 & \quad Boilers                            & 24.8 \\
\quad Ground-Source Heat Pump                   & 15.8 & \quad Condensing Boilers                 & 14.7 \\
\quad Other Heat Pump                           & 6.1  & \quad No Information                     & 22.9 \\
\midrule
\textbf{Within ``No Heating'':} Uncond. Special Use (91.0\%) & \multicolumn{2}{l}{Production (5.4\%)} & \\
\bottomrule
\end{tabular}
\end{table}

An examination of the low-demand stratum ($<=40$ kWh/m2a, N=16,258) reveals a structural bifurcation where the values are heavily dominated by a combination of unheated volumes and diverse heat pump technologies. Specifically, the sharp artifact peak near zero is highly correlated with records designated as having "No Heating" (34.9\%). Cross tabulation confirms that 91.0\% of these unheated records are officially categorized as unconditioned special-use structures. Consequently, this specific 0 kWh/m2a peak reflects unheated spatial volume rather than residential thermal efficiency anomalies. Conversely, the true operational low-energy peak centered near 25 kWh/m2a is heavily dominated by heat pump technologies. When aggregated, air-source (30.7\%), ground-source (15.8\%), and other heat pump types (6.1\%) account for a combined 52.6\% of the entire low-demand stratum. This secondary clustering provides the empirical signature of real-world market penetration driven by modern building standards and localized renewable energy mandates. The high-demand stratum ($> 40\text{ kWh/m}^2\text{a}$) encompasses $16,354$ observations and is predominantly composed of traditional residential architectures. Within this group, building energy supplies rely primarily on centralized systems, led by district heating ($30.3\%$), standard boilers ($24.8\%$), and condensing boilers ($14.7\%$).

\subsection{Spatiotemporal and District-Level Convergence}

\begin{figure}[]
    \centering
    \includegraphics[width=0.85\textwidth, trim={0cm 0cm 0cm 0.1cm}, clip]{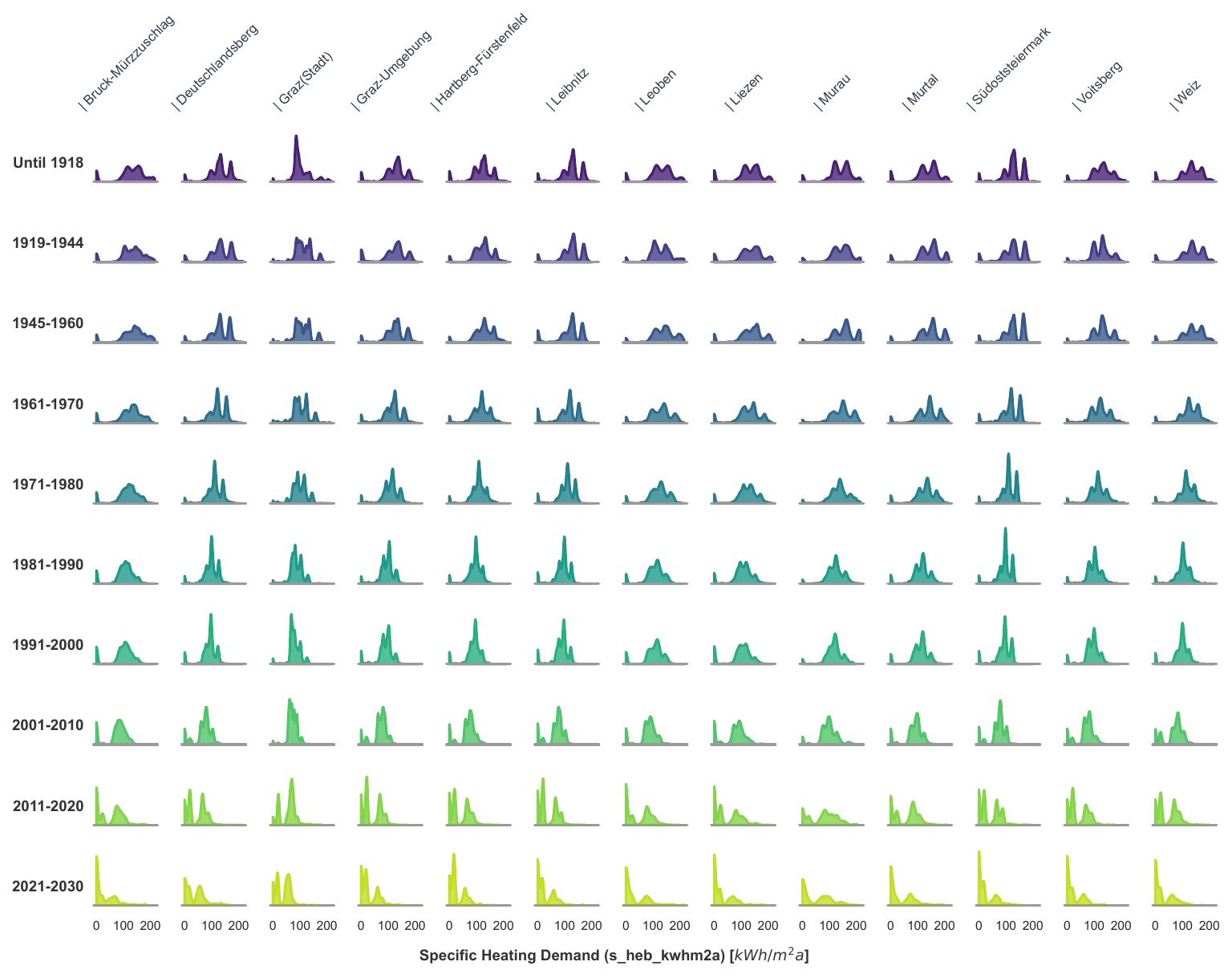}
    \caption{Matrix facet grid of kernel density estimations illustrating the localized spatiotemporal distribution of specific heating demand, bounded between the 1st and 99th percentiles across Styrian political districts (columns) and building construction eras (rows). Shared horizontal axes showcase regional convergence toward uniform low-energy profiles over time.}
    \label{fig:s_heb_spatiotemporal_matrix}
\end{figure}

To evaluate whether this structural transformation progressed uniformly across space, a spatiotemporal matrix analysis was conducted (Figure~\ref{fig:s_heb_spatiotemporal_matrix}). The specific heating demand was faceted simultaneously across chronological construction eras (rows) and political districts of Styria (columns). The resulting matrix of localized ridge line kernel density estimations isolates regional variations in the pace and efficacy of thermal efficiency improvements.

The localized distributions demonstrate that while historical thermal performance varies between districts, the overarching temporal trajectory of modern structural convergence remains consistent across all regions. In older building categories, urban centers and rural alpine districts exhibit distinct variances in the width and peak positioning of their heating demand distributions. This spatial heterogeneity highlights different baseline historical building materials, architectural traditions, and socioeconomic variables—such as the high density of industrial zones versus residential typologies, alongside varying microclimates driven by mountainous topography. Despite these initial localized discrepancies, the distribution profiles shift leftward simultaneously across all columns. This uniform contraction spatially validates the systemic impact of regional building code amendments and harmonized thermal insulation standards over purely geographic or localized economic variables. In recent construction cohorts (post-2000), every district converges toward relatively sharp low-energy density peaks. This cross-regional alignment indicates that modern building mandates have successfully reduced spatial disparities in new-construction thermal efficiency across Styria.

\begin{figure}[]
    \centering
    \includegraphics[width=0.85\linewidth]{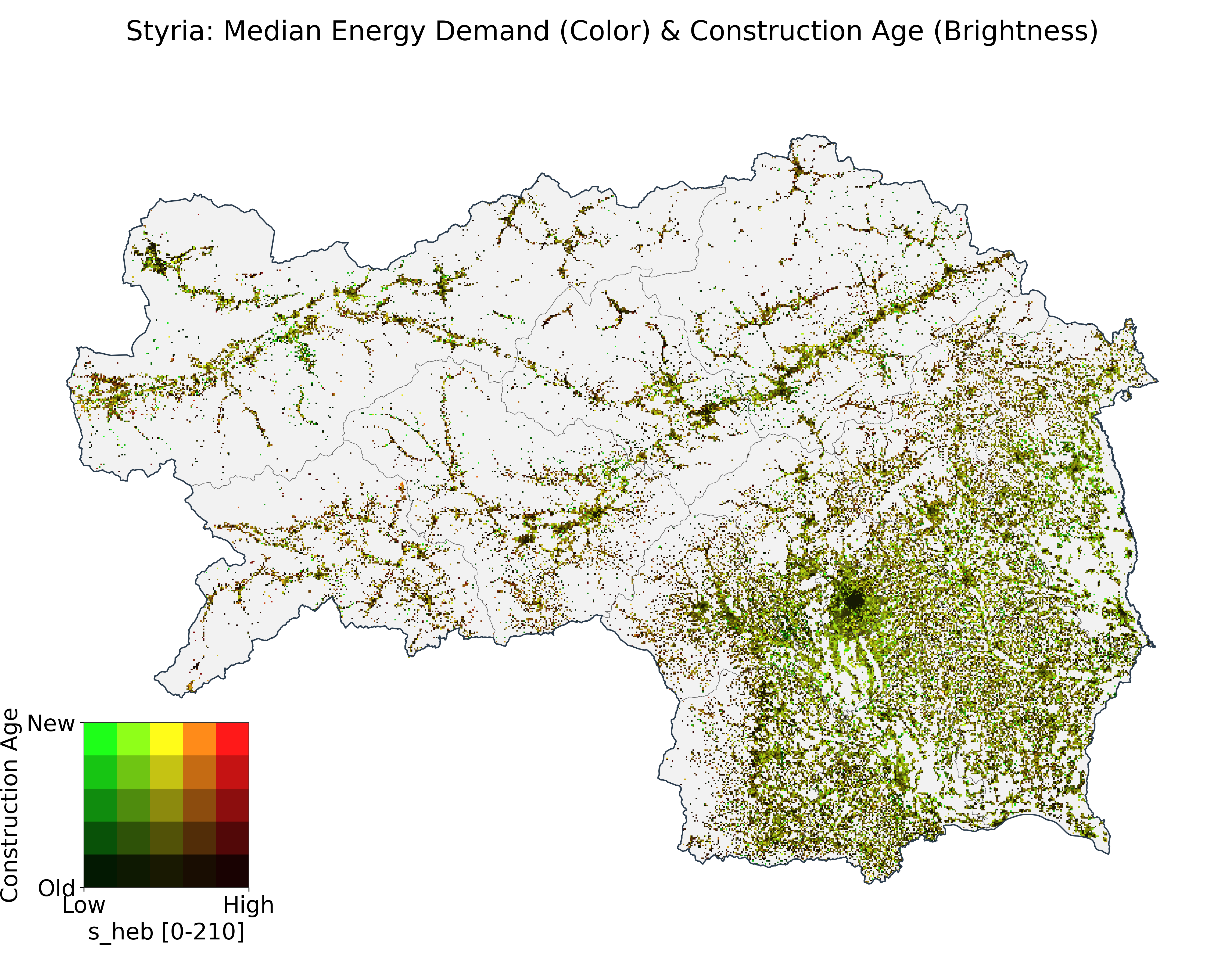}
    \caption{Bivariate gridded choropleth map of Styrian cells crossing median specific heating demand ($s\_heb\_kwhm2a$, mapped to hue) with the modal building construction period (mapped to brightness value). The inset matrix (lower left) illustrates the two-dimensional parameter classification schema.}
    \label{fig:energy_vs_age_hsv_median}
\end{figure}

\subsection{Macro-Spatial Clustering and Regional Topographical Disparities}

Complementing the matrix grid, the bivariate choropleth map in Figure~\ref{fig:energy_vs_age_hsv_median} illustrates the explicit spatial intersection between the median specific heating demand ($s\_heb\_kwhm2a$) and the modal building construction age calculated within each geographic grid cell. Color hue represents localized energy performance, transitioning from green (low demand; $1^{\text{st}}$ percentile core) to red (high demand; $99^{\text{th}}$ percentile core). Color value (brightness) indicates chronological age based on the dominant building cohort per cell, scaling from dark (older construction periods, e.g., up to 1918) to bright (modern construction periods). The inset 2D legend matrix (lower left) illustrates the bivariate color mapping rules used to distinguish historical structures from modern clusters, while thin dark gray lines delineate political district boundaries. Spatial patterns within the map demonstrate regional differences in thermal performance across the province. Specifically, grid cells situated in the southeastern region of Styria exhibit a higher concentration of energy-efficient profiles (represented by green hues) relative to the mountainous regions, where higher specific heating demands persist.

\begin{figure}[htbp]
    \centering
    \includegraphics[width=0.6\linewidth]{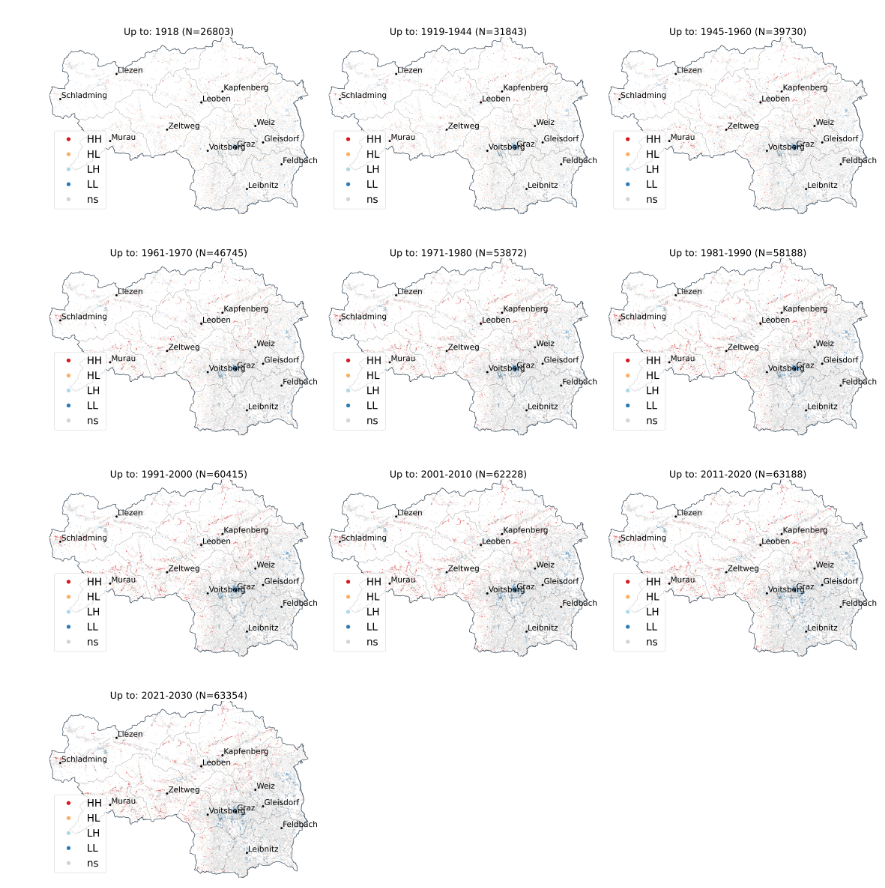}
    \caption{Spatio-temporal LISA cluster maps ($p \le 0.05$) tracking the cumulative evolution of Styrian specific heating demand ($s\_heb\_kwhm2a$) across successive building construction periods}
    \label{fig:lisa_cluster_styria}
\end{figure}

To isolate statistically significant spatial macro-patterns, Local Indicators of Spatial Association (LISA) cluster maps \cite{anselin1995local} were generated (Figure~\ref{fig:lisa_cluster_styria}). These map the cumulative spatial evolution of specific heating demand ($s\_heb\_kwhm2a$) across Styria over distinct historical building eras. Spatial clusters are calculated using a row-standardized Queen contiguity weight matrix at a significance threshold of $p \leq 0.05$. High–High clusters (red) indicate hot spots of high-energy demand cells surrounded by similar high-demand neighbors; Low–Low clusters (blue) pinpoint efficient building clusters. Spatial outliers are represented by High–Low (orange) and Low–High (light blue) regions, while gray regions indicate no statistically significant spatial clustering. The spatial distribution reveals that Low–Low clusters are predominantly concentrated within the southeastern region of Styria, including the urban center of Graz. Conversely, the remaining geographic areas, characterized by alpine topography, contain the majority of the High–High clusters. This spatial variance corresponds with the evaluations derived from both Figure~\ref{fig:s_heb_spatiotemporal_matrix} and Figure~\ref{fig:energy_vs_age_hsv_median}, which consistently demonstrate lower thermal efficiency profiles within the alpine zones of the province. Furthermore, these regional configurations demonstrate temporal stability, persisting across the successive construction milestones analyzed.

To complement the visual spatial analysis, Table~\ref{tab:spatial_clusters_timeline} 
provides a quantitative evaluation of the cumulative distribution of LISA cluster types 
across successive construction milestones. The dataset tracks a substantial spatial 
expansion, with the active grid footprint increasing from $26,795$ cells in the earliest historical cohort (\textit{Up to  1918}) to $63,346$ cells by the final modern milestone. Despite this more than two-fold increase in total analyzed spatial units ($N$), the relative proportional distribution of the clustering classifications remains stable across the entire timeline. However, a spatial examination reveals distinct regional polarities. The \textit{High-High} cluster proportion consolidates around $6.6\%$ in modern eras. Visually, see Figure \ref{fig:lisa_cluster_styria}, these hot spots heavily dominate the north-western territory of Styria. This persistent concentration is highly correlated with regional alpine building typologies, a historically older building stock, and elevated baseline thermal requirements dictated by the localized mountain climate.

Conversely, the \textit{Low-Low} spatial efficiency clusters remain between $5.7\%$ and $6.0\%$, predominantly anchoring within the urban center of Graz and expanding moderately into the south-eastern lowland areas. To explore the underlying structural factors behind the observed spatial energy clusters, the building stock was categorized into two distinct macro-regions based on Styrian district boundaries. The Alpine cohort comprises the predominantly mountainous and upper districts of Liezen, Murau, Murtal, Leoben, Bruck-Mürzzuschlag, and Voitsberg. Conversely, the Non-Alpine cohort represents the lower-lying, suburban, and urban eastern and southern districts, including Graz (Stadt), Graz-Umgebung, Deutschlandsberg, Leibnitz, Südoststeiermark, Weiz, and Hartberg-Fürstenfeld.

When evaluating the architectural timelines of these regions aggregated into broad regulatory eras (Table \ref{tab:building_age}), a structural divergence emerges that serves as a plausible contributing factor to the regional energy variations. The Non-Alpine lowlands feature a substantially higher proportion of modern expansion built after 1970 ($51.08\%$ compared to $40.62\%$ in the Alpine region). This 10.46 percentage point gap represents a macro-period characterized by the progressive introduction of stricter thermal insulation frameworks following the 1973 oil crisis, meaning over half of the lowland building stock benefits from modern efficiency standards.

\begin{table}[htbp]
\centering
\caption{Structural Profile of Building Stock by Region Type (\%)}
\label{tab:building_age}
\begin{tabular}{lcccc}
\toprule
\textbf{Region Type} & \textbf{\begin{tabular}[c]{@{}c@{}}Pre-1970\end{tabular}} & \textbf{\begin{tabular}[c]{@{}c@{}}Post-1970\end{tabular}} & \textbf{\begin{tabular}[c]{@{}c@{}}Unknown \end{tabular}} & \textbf{Total} \\ \midrule
Alpine               & 36.44\%                                                                                & 40.62\%                                                                             & 22.94\%                                                                                    & 100.0\%        \\
Non-Alpine           & 34.39\%                                                                                & 51.08\%                                                                             & 14.53\%                                                                                    & 100.0\%        \\ \bottomrule
\end{tabular}
\end{table}

Simultaneously, the Alpine region holds a slightly larger share of known uninsulated pre-1970 structures ($36.44\%$ vs. $34.39\%$). This historical imbalance is likely further compounded by a notable discrepancy in registry data availability: the Alpine region contains a significantly higher proportion of buildings with unknown construction periods (Unknown at $22.94\%$ vs. $14.53\%$ in the Non-Alpine lowlands). We hypothesize that the elevated data deficit observed within the Alpine registry does not occur at random, but rather functions as a proxy for older, rural, or agricultural properties that have bypassed recent property transactions or building permit updates. Under this assumption, the data gap likely masks an unaccounted share of uninsulated, legacy structures. Consequently, we propose that this lower structural penetration of modern, energy-efficient housing stock serves as an explanatory variable for the persistent, higher baseline specific heating demand observed within the Alpine clusters. While the disproportionate share of unclassified records in the Alpine zone creates a degree of epistemic uncertainty, the localized spatial clustering of high energy demand in these districts implies that the data deficit does not obscure highly efficient modern cohorts. Rather, it underscores the structural inertia of rural registries, where property turn-over and subsequent energy certificate mandates occur at a slower rate than in urbanized, non-alpine growth centers. 

\begin{table}[]
\centering
\caption{Percentage Distribution of Spatial Clusters Over Time with Sample Sizes}
\label{tab:spatial_clusters_timeline}
\begin{tabular}{lcccccc}
\toprule
\textbf{Timeline} & \textbf{Total Cells ($N$)} & \textbf{High-High (\%)} & \textbf{High-Low (\%)} & \textbf{Low-High (\%)} & \textbf{Low-Low (\%)} & \textbf{Not Significant (\%)} \\
\midrule
Up to 1918  & 26,795 & 7.0 & 7.1 & 3.9 & 6.5 & 75.5 \\
Up to 1944  & 31,833 & 6.8 & 6.1 & 4.0 & 6.3 & 76.9 \\
Up to 1960  & 39,714 & 6.7 & 4.9 & 3.5 & 5.6 & 79.3 \\
Up to 1970  & 46,733 & 6.8 & 4.4 & 3.2 & 4.8 & 80.8 \\
Up to 1980  & 53,857 & 6.8 & 4.0 & 3.3 & 5.1 & 81.1 \\
Up to 1990  & 58,177 & 6.4 & 4.0 & 3.1 & 5.3 & 81.3 \\
Up to 2000  & 60,408 & 6.0 & 3.7 & 2.7 & 5.2 & 82.3 \\
Up to 2010  & 62,219 & 6.6 & 4.0 & 3.0 & 5.7 & 80.8 \\
Up to 2020  & 63,180 & 6.6 & 4.2 & 3.0 & 6.0 & 80.1 \\
Up to 2030  & 63,346 & 6.4 & 4.0 & 2.9 & 5.8 & 81.0 \\
\bottomrule
\end{tabular}
\end{table}

In summary, the spatiotemporal and structural analysis demonstrates a systematic reduction in specific heating demand across Styria over successive construction eras, alongside persistent regional variances. While modern regulatory standards and increased heat pump adoption have standardized low-energy profiles for recent cohorts across all political districts, the historical building stock retains significant structural differences. The concentration of elevated heating demand clusters in the Alpine macro-region, coupled with lower registry data completion rates, indicates that geographic factors and regional property turnover rates influence the pace of building stock transformation. These results suggest that uniform provincial policy frameworks interact directly with localized structural baselines, highlighting the potential utility of regionally differentiated renovation strategies to address the remaining high-demand clusters. Beyond policy implications, this analysis establishes the methodological rationale for the downstream load disaggregation task. Since transformer-level net loads represent aggregated consumption from buildings with heterogeneous thermal characteristics, heating technologies, and climatic exposure, the underlying relationship between observable net load and latent heat pump demand cannot necessarily be assumed to remain uniform across regions. The identified spatial and structural heterogeneity therefore motivates the decomposition of the disaggregation problem into comparatively homogeneous regional learning spaces, rather than approximating the entire regional demand distribution through a single global model. Furthermore, the analysis provides physically informed priors for building-level heat demand simulation, feature engineering, and the subsequent identification of regional transformer clusters. In this context, the spatiotemporal analysis constitutes an integral methodological component of the proposed \emph{MoCE} framework, bridging the characteristics of regional heat demand with the design of specialized data-driven disaggregation models.

\section{Data Harmonization and Simulation of Heat Pump Electrical Load Profiles}
\label{sec:data-harmonization-sim-framework}

The lack of behind-the-meter heat pump measurements necessitates the generation of representative electrical load profiles to support the downstream transformer-level disaggregation task (Section~\ref{sec:load-disaggregation-moce}). To address this limitation, we develop a simulation framework that integrates building-stock ($B$) information, transformer service areas ($T$), customer structures ($C$), and localized weather ($W$) indicator. The underlying strategy is to simulate building-level heat demand profiles within a parametric space defined by building characteristics, climatic conditions, and heating technologies, and subsequently aggregate these profiles to their respective transformers. For this purpose, we utilize \emph{demandlib}~\cite{krien_uwe_2025_15181364} to generate hourly heat demand profiles and technology-specific Coefficient of Performance (COP) time series derived from the \emph{when2heat} study~\cite{ruhnau2019time} to convert heat demand into electrical demand.

\begin{figure}[htbp]
    \centering
    \includegraphics[width=1\textwidth, trim={0cm 1.2cm 0cm 0cm}, clip]{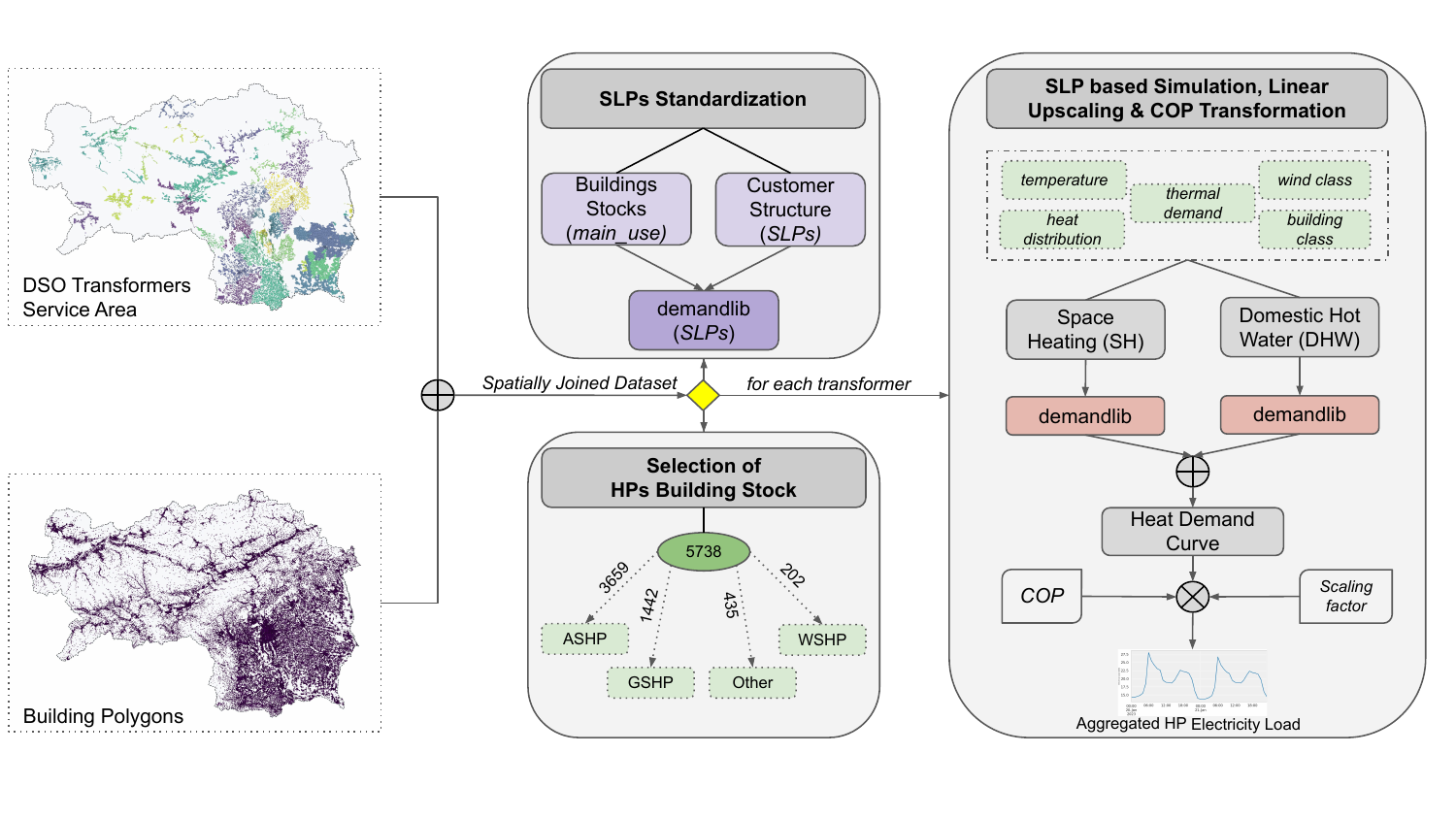}
    \caption{Overview of the Simulation Framework: Integrating SLP-based upscaling and COP-based electrical load transformation}
    \label{fig:simulation-framework}
\end{figure}

The simulation framework is shown in Figure~\ref{fig:simulation-framework}. The workflow comprises three main stages: spatial integration and identification of heat pump-equipped buildings, standardization and simulation of building-level demand profiles, and transformer-level aggregation through customer structure-based upscaling.

\subsection{Spatial Integration and Heat Pump Identification}
\label{subsec:spatial-joining}

Data source $T$, provided by the DSO, comprises 15-minute resolution net load time series for 196 transformers, with corresponding geospatial service areas available for a subset of 77 transformers. To establish the spatial relationship between transformer service areas and the underlying building stock, a geospatial intersection is performed between sources $T$ and $B$.
In instances where a building cell overlaps multiple transformer polygons, buildings are probabilistically assigned to the respective transformers using their proportional areal overlaps as assignment weights. This intersection resulted in a subset of 277,974 buildings.

Heat pump-equipped buildings are identified using the primary heating system attribute (\emph{hs\_1}), given the substantially incomplete coverage of secondary and tertiary heating system indicators. This selection results in 5,738 buildings, representing approximately 2.1\% of the intersected building stock. The identified installations are categorized into Air-Source Heat Pumps (ASHPs), Ground-Source Heat Pumps (GSHPs), Water-Source Heat Pumps (WSHPs), and installations with unspecified technology. ASHPs constitute the predominant technology, with approximately 2.5 times the number of GSHP installations. Given their regional prevalence, the unspecified installations, accounting for approximately 7\% of the identified heat pumps, are assigned to the ASHP category for simulation purposes.

The integration of these independently acquired datasets is conditioned on two assumptions. First, the building stock identified within the spatially intersected territories is assumed to remain representative of the underlying regional demand characteristics despite potential discrepancies in actual DSO service coverage. Second, temporal consistency is assumed between the transformer and customer structure datasets covering 2023--2024 and the building-stock information acquired in 2025, implying no substantial structural changes during the intervening period that would invalidate their integration.

\subsection{Load Profile Standardization and Simulation}
\label{subsec:simulation-building}

The simulation of building-level heat demand requires a common representation of building usage classifications from source $B$ and customer Standard Load Profiles (SLPs) from source $C$. Both sources are therefore combined into the BDEW heat load profile classification scheme implemented within \emph{demandlib}. This establishes a common categorical space, expressed as $B \rightarrow BDEW_{\mathrm{SLPs}} \leftarrow C$, through which the simulated building stock can be related to the actual DSO customer structure.

For each building, SLP assignment is determined by its primary usage classification, while additional parameters describing thermal efficiency, wind exposure, construction and renovation history, and heat emission systems are derived from the available building-stock information. The resulting space heating (SH) and domestic hot water (DHW) demand profiles are scaled according to their respective annual demand values. The detailed thermal demand formulation, SLP standardization scheme, and building parameterization are provided in ~\ref{app:simulation-methodology}.

Let $B_{k,n}$ denote building $k$ associated with transformer $n$, and $s \in \mathcal{S}$ denote its assigned SLP category. The electrical heat pump demand of the building is expressed as

\begin{equation}
    P_{k,n}(t) =
    \frac{
        Q_{k,n}^{SH}(t) + Q_{k,n}^{DHW}(t)
    }{
        \eta_{hp_k}(t)
    },
    \label{eq:building-hp-electrical-demand}
\end{equation}

where $Q_{k,n}^{SH}(t)$ and $Q_{k,n}^{DHW}(t)$ represent the simulated hourly thermal demand for SH and DHW, respectively, and $\eta_{hp_k}(t)$ represents the time-dependent COP corresponding to the assigned heat pump technology. This formulation includes both building-specific thermal demand characteristics and the operational efficiency of the respective heat pump technology under localized climatic conditions.

\subsection{Transformer-Level Aggregation and Upscaling}
\label{subsec:transformer-aggregation-upscaling}

The spatial integration reveals variations between the building stock represented in source $B$ and the customer structure recorded in source $C$. To account for these variations, we employ an SLP-specific linear upscaling strategy, conditioned on the assumption that buildings belonging to identical standardized SLP categories exhibit sufficiently comparable demand characteristics. This approach allows the simulated profiles to be adjusted according to the customer structure associated with each transformer.

\begin{figure}[htbp]
    \centering
    \includegraphics[width=1\textwidth]{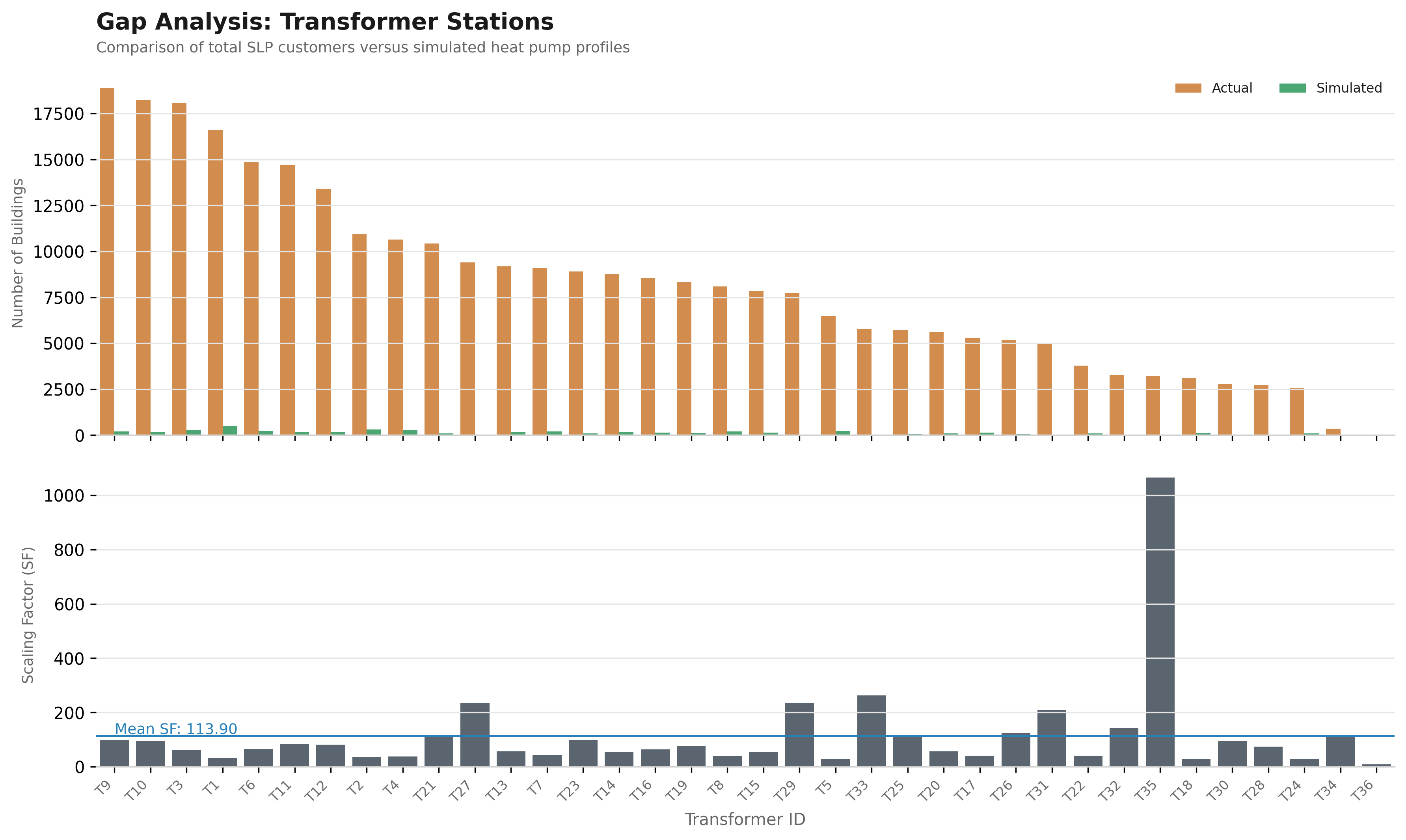}
    \caption{Customer Structure ($C$) vs Simulated Heat Pump-Equipped Building Stock ($B$) Gap Analysis}
    \label{fig:transformers-landsteiermark-slps-gap-analysis}
\end{figure}

Figure~\ref{fig:transformers-landsteiermark-slps-gap-analysis} illustrates the discrepancies between the actual SLP customer counts and the simulated building stock across transformers. The analysis reveals substantial variation in the required upscaling, with a reported mean scaling factor of 113.90 and particularly pronounced discrepancies for transformers such as T35, where scaling factors exceed 1,000. Conversely, T36 represents a boundary case characterized by negligible customer counts and simulated building coverage. These variations highlight the importance of accounting for regional variations in data coverage when constructing representative transformer-level demand profiles, while also introducing uncertainty associated with the magnitude of the required extrapolation.

The final electrical heat pump load profile for transformer $n$ is obtained by aggregating the simulated building-level profiles within each SLP category and applying the corresponding scaling factor:

\begin{equation}
    P_{\mathrm{total},n}(t)
    =
    \sum_{s \in \mathcal{S}}
    \omega_{n,s}
    \sum_{B_{k,n} \in \mathcal{B}_{n,s}}
    P_{k,n}(t),
    \label{eq:transformer-hp-load}
\end{equation}

where $\mathcal{B}_{n,s}$ denotes the set of simulated heat pump-equipped buildings assigned to SLP category $s$ within transformer $n$, and $\omega_{n,s}$ represents the corresponding SLP-specific scaling factor derived from the harmonized customer structure. The resulting hourly transformer-level electrical demand profiles serve as the simulated reference targets for training and evaluating the proposed \emph{MoCE} load disaggregation framework.

\section{Load Disaggregation---Mixture of Clustered Experts (MoCE)}
\label{sec:load-disaggregation-moce}

In the following, we describe the load disaggregation methodology based on the Mixture of Clustered Experts (\emph{MoCE}) learning principle to disaggregate transformer net load load into heat pump load profiles. We propose a two-stage framework to address the inherent heterogeneity and hierarchical noise characteristics of transformers net load sequences. Unlike residential NILM, which identifies distinct appliance signatures within a household, transformer-level disaggregation must account for the stochastic overlap of hundreds of diverse load profiles. Recall that DSO infrastrucutre supports a wide variety of customer structures (Table~\ref{tab:dso-load-profiles-desc}), the diversified load profiles and stochasticity, as observed in the previously shown in Figure~\ref{fig:transformers-24hour-profile}, particularly make it challenging to identify target loads for a given input net load.  

\subsection{Problem Formulation \& Learning Framework}
\begin{figure}[htbp]
    \centering
    \includegraphics[width=1\textwidth, trim={1cm 4.5cm 1cm 2.5cm}, clip]{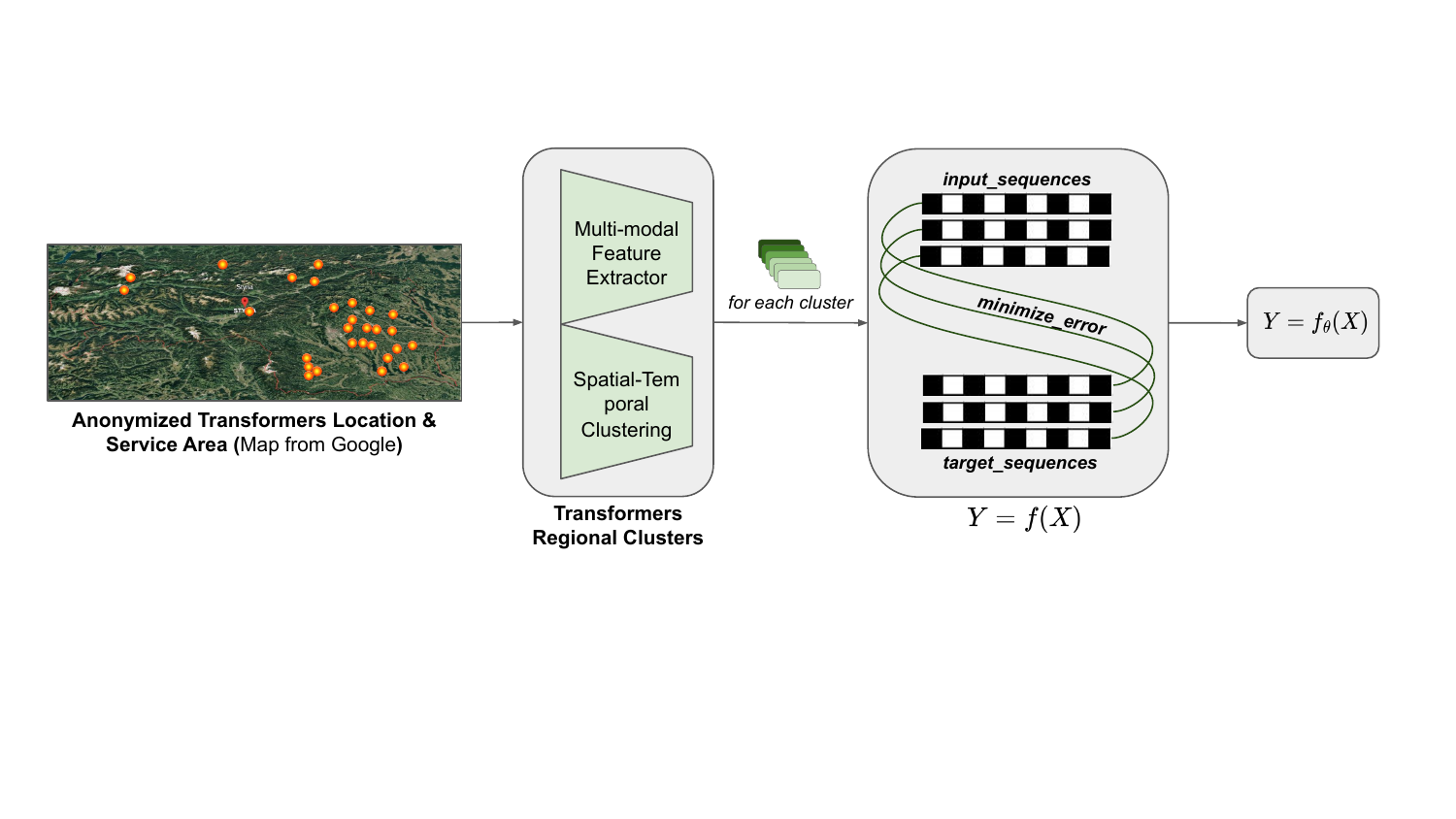}
    \caption{Proposed Mixture of Clustered Experts (MoCE) Framework for Transformer Level Load Disaggregation}
    \label{fig:moce-framework}
\end{figure}

The proposed learning framework is presented in Figure~\ref{fig:moce-framework}. In the first stage, hierarchical clustering is used as a mean for pattern discovery shared across transformers net load characteristics and within clusters temporal seqeuences similarities. In particular, transformers are grouped together through clustering technique to identify behavioral archetypes. We call them ``behavioral" because they characterize the unique net load signatures and consumption patterns pertinent to all the transformers' customer base that are representative of the cluster. Additionally, these clusters capture how transformers respond to external factors, such as temperature fluctuations (Figure~\ref{fig:transformers-24hour-profile}), and internal composition, such as diversified customer base (Figure~\ref{fig:transformers-landsteiermark-slps-gap-analysis} and Table~\ref{tab:dso-load-profiles-desc}). Following this, sequence-based clustering~\cite{liao2005clustering} is applied within each cluster to form localized temporal archetypes, grouping sequences with identical diurnal profiles to capture short-term variation and micro-level demand dynamics across transformers. Once these clusters are generated, the second stage utilizes Sequence-to-Sequence (\seqseq) models trained as specialized ``experts " on each cluster. In other words, the framework prioritize context-aware disaggreagtion rather than ``one (model) fits all" or separate models for every transformer, which is computationally expensive and less scalable.

\paragraph{\textbf{Load Disaggregation}}
The primary objective of load disaggreation is to decompose a composite, aggregate signal into its individual constituent profiles without the need for intrusive sub-metering. Formally, let $P_{total}(t)$ represent the aggregate net load sequence observed at the main distribution point (e.g., transformer node) over a discrete global time horizon $t \in \{1, 2, \cdots, T\}$. This aggregate demand is the linear combination of $M$ discrete localized consumption components alongside a background noise term, experessed as:
\begin{equation}
    P_{total}(t) = \sum_{i=1}^{M}p_{i}(t) + e(t)
    \label{equ:nilm-task}
\end{equation}

where $p_{i}(t)$ is the hidden power signature sequence of the $i$-th individual appliance type such as localized heat pumps and $e(t)$ denotes unmeasured residual noise at time ste $t$. However, unlike classical NILM, our task is to identify heat load sequence only, regardless of the full decomposition into multiple constituents end-use devices or in our case sectors. Therefore, the load disaggregation task is framed as a target specific load identification. Rather than full signal decomposition, our objective is to identify localized heat pump consumption profile directly from the aggregate net load sequence of the transformer. To do so, we make modification to the above equation~\ref{equ:nilm-task}. For a global time horizon $t \in \{1,2, \cdots, T\}$, the transformer's aggregate load is expressed as the sum of the target of heat pump load and other collective loads:

\begin{equation}
    P_{net\_load}(t) = p_{heat\_pump}(t) + p_{others}(t)
    \label{equ:modified-nilm}
\end{equation}

here, $p_{others}(t)$ represent all other non-target loads and noise.~The main objective of our framework is to learn a mapping function that accurately extract hidden sequence $\hat{Y} = \hat{p_{heat\_pump}}$ while filtering out the confounding baseline variations. Since solving this inverse problem directly on the entire global horizon $T$ is computationally expensive and structurally inefficient, the sequence must be split into localized sequence segments. To achieve this, the continuous time series of length $T$ is partitioned into a set of sequential, non-overlapping subsets of length $W$ (where $W \ll T$). Each sub-sequence serve as a structural snippet of the total load, framing the disaggregation objective as a \seqseq mapping task over an isolated window horizon. 

\paragraph{\textbf{Mixture of Clustered Experts (MoCE)}}
Machine learning methods are basically optimization functions that either learn the probability distribution or decision boundary for the given data. Contrary to unsupervised learning~\cite{hofmann2001unsupervised}, supervised methods~\cite{kotsiantis2007supervised} are predominantly used due to their learning effectiveness and higher predictive accuracy. Simply put, supervised machine learning finds the optimal parameter vector $\theta$ to make a model $f_{\theta}(X)$ best approximate an unknown target function $Y=f(X)$, using $n$ pairs of labeled training data. The $n$ training pairs represent the inputs and their corresponding targets, denoted as $\{(x_k, y_k)\}_{k=1}^{n}$. Each input $x_k$ is a $d$-dimensional column vector residing in a high-dimensional space, such that $x_k \in \mathbb{R}^d$, where the $d$ individual elements represent the distinct features characterizing the underlying data distribution. Collectively, these inputs form an $n \times d$ design matrix $X \in \mathbb{R}^{n\times d}$, where rows correspond to unique observations and columns correspond to features. The target $y_k$ represent the ground truth labels, which can be continuous scalar values $y_k \in \mathbb{R}$ (or vectors $y_k \in \mathbb{R}^m$) in the case of a regression task, or discrete members from a finite set of classes $y_k \in \{1, \cdots ,C\}$ for a classification task. The model parameters are optimized by minimizing a specific objective functions; for regression tasks, this is typically Mean Absolute Error (MAE) or Mean Squared Error (MSE). The exact formulation of objective function depends on the chosen model architecture. For instance, Encoder-Decoder networks~\cite{wen2023time} utilized in deep learning often employ cross-entropy or MSE loss, where as XGBoost~\cite{chen2016xgboost} minimizes a customized regularized objective function that penalizes tree complexity. 

In a standard \seqseq setting, the model learns a direct non-linear mapping from an input sequence matrix to a target sequence vector over a historical window of length $W$. For a single window, let the input sequence matrix be denoted as:

\begin{equation}
    X = [x_1, x_2, \cdots, x_W] \in \mathbb{R}^{W\times v}
    \label{equ:input-sequence-seq2seq}
\end{equation}
where $x_w \in \mathbb{R}^v$ is the $v$-dimensional vector containing the normalized transformer net load and auxiliary features (meteorological, cyclic, and calendar variables) at time step $t$. The corresponding ground truth sequence is defined as:

\begin{equation}
    Y = [y_1, y_2, \cdots, y_W] \in \mathbb{R}^W
    \label{equ:output-sequence-seq2seq}
\end{equation}
where $y_w \in \mathbb{R}$ represents the raw target consumption (e.g., heat pump load) at time step $t$.

The \seqseq model, parameterized by weights $\theta$, processes the input sequence to generate a sequence of predictions $\hat{Y}$:

\begin{equation}
    \hat{Y} = f_\theta(X)
\end{equation}
\begin{equation}
    \hat{Y} = [\hat{y}_1, \hat{y}_2, \cdots, \hat{y}_W] \in \mathbb{R}^W
\end{equation}

The parameters $\theta$ are optimized by minimizing the MSE between the predicted and the ground truth sequence across all training windows:

\begin{equation}
    \min_{\theta} \mathcal{L}(\theta) = \frac{1}{W} \sum_{t=1}^{W} \left( y_t - \hat{y}_t(\theta) \right)^2
    \label{equ:error-minimization}
\end{equation}

Now we define our overall \emph{MoCE} formulation for the disaggregation task. First, we identify clusters (behavioral archetypes) of transformers that contextually as well as spatially behave similarly to the regional demand by utilizing a consolidated feature matrix that captures their unique transformers, environmental and spatial characteristics. Specifically, we extract a multi-modal feature vector for each transformer consisting its regional weather sensitivity coefficient, its peak in-fed generation, and load ratio. To encode grid infrastructure and its transformer specific capacities, we include the average power consumption and peak demand which are further combined with spatial coordinates and distribution of standard residential load profiles per transformer. By grouping these attributes into a single matrix, we can effectively cluster the transformer network based on shared spatio-temporal dynamics before feeding them into the disaggregation framework. Furthermore, raw sequence-based clustering is applied within each primary cluster to form disjoint sub-groups, enabling micro-level pattern discovery that further granularizes the shared characteristics of the transformers.

To form clusters, we rely on $K$-means clustering method to partition the transformers network into distinct regional clusters. $K$-means is specifically chosen due to its computational scalability, simplicity and efficiency in handling high-dimensional feature matrices while producing distinct geometric boundaries~\cite{liao2005clustering}. Once these clusters are generated, we employ \seqseq models to fine-tune on input-output sequence (Equation~\ref{equ:input-sequence-seq2seq} \&~\ref{equ:output-sequence-seq2seq}) to minimize the error between predictions and ground truth (Equation~\ref{equ:error-minimization}) during training. In particular, this fine-tuning is done separately on each cluster assigned transformers sequences. For each input sequence, the corresponding target heat pump consumption sequence is isolated to learn a direct non-linear mapping function. Along with net load sequences, the input feature space includes dynamic time-series features essential for capturing routinely, cyclic and diurnal patterns. Specifically, the feature space incorporates weather indicators including Heating Degree Hours (\(\text{HDH}\))~\cite{lindberg2017impact}, which is further normalized alongside the net load by transformer capacity and standard load profile customer counts to guarantee scale-invariant learning. To account for deterministic routines, the inputs are padded with calendar variables including day-of-the-week, weekend flags, and Austrian state-specific holidays combined with continuous trigonometric embeddings (\(\sin \) and \(\cos \) transformations) of the diurnal hour cycle to resolve boundary discontinuities between consecutive days~\cite{lindberg2017impact}.

\subsection{Model Training \& Evaluation Scheme}
For model training, the framework uses three distinct learning techniques: \xgboost (XGB), a non-sequential, tree-based ensemble approach; an LSTM-based \encoderdecoder (ED), a recurrent deep learning architecture; and BERT4\-NILM, a bidirectional Transformer architecture originally developed for non-intrusive load monitoring~\cite{yue2020bert4nilm}. While the ED model represents a natural architectural choice due to its inherent capacity for \seqseq learning, analogous to the principles of language translation~\cite{sutskever2014sequence}, incorporating XGB allows us to investigate whether the engineered feature space possesses sufficient predictive power even for non-sequential learning techniques. BERT4NILM extends this comparison to attention-based learning, providing an established NILM architecture against which the disaggregation capabilities of the existing experts can be evaluated. Within the proposed \emph{MoCE} framework, these three modeling techniques are hereafter denoted as \MXGB{} (MoCE--XGBoost), \MED{} (MoCE--Encoder--Decoder), and \MBERT{} (MoCE--BERT4NILM). Further, we investigate whether the transformers clustering done by the \emph{MoCE} framework offers advantages over conventional global learning. For this purpose, globally trained counterparts of XGB, ED, and BERT4NILM denoted as \GXGB{} (Global--XGBoost), \GED{} (Global--Encoder--Decoder) and \GBERT{} (Global--BERT4NILM), respectively, are developed, where a single model learns from the combined sequences of all transformers without spatial or temporal clustering. The resulting six modeling configurations help to examine both the contribution of clustered expert learning and the relative effectiveness of different expert architectures.

All models are formulated to solve a multi-output regression task, estimating continuous heat pump electrical load sequences from corresponding hourly sampled transformer net load sequences and auxiliary features. The sequences are resampled on an hourly basis and preliminary sensitivity analyses across multiple window sizes (specifically 6, 8, 12, and 24 hours) revealed no substantial differences in disaggregation performance. Hence, a 24-hour input and output sequence is selected to capture complete diurnal demand cycles. BERT4NILM is adapted from its original univariate appliance-level disaggregation setting to a multivariate transformer-level regression task. The adaptation retains its principal architectural components, namely convolutional feature extraction, temporal pooling, learnable positional embeddings, bidirectional self-attention, and transposed convolution for sequence reconstruction. However, the original masked learning and appliance-state-dependent training objectives are replaced by a continuous regression objective, consistent with the ED model.

Within the \emph{MoCE} framework, \MXGB{} and \MED{} are individually fine-tuned for each cluster. For \MXGB{}, the \xgboost model, wrapped in a MultiOutputRegressor, is optimized using a \emph{Randomized Search} utility across four main dimensions: tree capacity and learning rate (\(n\_estimators, learning\_rate\)), tree complexity (\(max\_depth, min\_child\_weight\)), row and feature sampling (\(subsample, colsample\_bytree\)), and regularization (\(gamma, reg\_alpha\)). For \MED{}, a grid of five distinct hyperparameter configurations is evaluated, varying the hidden layer dimensionality (\(hidden\_size \in \{64,128,256\}\)) and network stacking depth (\(num\_layers \in \{2,3\}\)). In contrast, \MBERT{} retains a fixed architectural configuration comprising two Transformer blocks, two attention heads, and a hidden dimensionality of 256. Similarly, \GXGB{} and \GED{} employ fixed hyperparameter configurations selected from their respective search spaces without additional hyperparameter optimization. For the deep learning architectures, optimization is done through a mean squared error objective, a \emph{ReduceLROnPlateau} learning rate scheduler, and an early stopping criterion monitoring validation loss with a patience of seven epochs. 

Model evaluation is conducted using a forward-chaining (expanding-window) time series cross-validation scheme across downstream folds. For comparative consistency, the predictions generated by \GXGB{}, \GED{} and \GBERT{} are also evaluated within the identified GeoClusters, with cluster membership serving exclusively as a post-hoc evaluation criterion rather than influencing their learning or inference processes. Within each GeoCluster, predictions are aggregated across the corresponding testing sequences to calculate four performance metrics: Mean Absolute Error (MAE), Root Mean Squared Error (RMSE), Coefficient of Determination (\(R^2\)), and Normalized Disaggregation Error (NDE)~\cite{martins2018application}. 

\begin{itemize}
    \item $MAE = \frac{1}{T} \sum_{t=1}^{T}|y_t - \hat{y}_t|$ --- computes average absolute error between the predictions and the ground truth. 

    \item $RMSE = \sqrt{\frac{\sum_{t=1}^{T} (y_t-\hat{y}_t)^2}{T}}$ --- computes the square root of the average square error (highly sensitive to large errors) in the original units for better interpretation. 

    \item $R^2 = 1 - \frac{\sum_{t=1}^{T} (y_t - \hat{y}_t)^2}{\sum_{t=1}^{T} (y_t - \bar{y})^2}$ --- computes the variance explained by the model through different input variables. A value close to 1 means most variation is explained. 

    \item $NDE = \frac{\sum_{t=1}^{T} (y_t - \hat{y}_t)^2}{\sum_{t=1}^{T} y_t^2}$ --- computes the normalized disaggregation error by calculating the ratio of the sum of squared error to the total of squared ground truth.
\end{itemize}

\section{Results \& Findings}  
\label{sec:results-and-findings}
Recall that not all available transformers within the dataset are originally geospatially mapped to the Styria region. Furthermore, preprocessing and data cleaning is applied to ensure stable learning. This involved performing a spatial join with the dataset \emph{B} (Section~\ref{sec:data-harmonization-sim-framework}), which inherently reduced the total transformers count. Following this join, the transformers data is further filtered to remove transformers with missing measurements over long horizon (in some cases one full season) due to temporary transformer shutdowns. This preprocessing resulted in a total of 36 transformers. In the following, we provide detailed analysis and insights gathered during the development and evaluation of the proposed disaggregation framework.

\subsection{Transformers \& Simulated Heat Pump Load Profiles Analysis}
\label{subsec:results-transf-heatpump-analysis}

Here we follow a top-down analysis approach. We begin with describing the temporal distribution of the transformers across two (2023 \& late Nov 2024). We then provide seasonal analysis on the verification and validation of simulated heat pump load profiles followed by the Generative Additive Modeling analysis to observe the heat pump demand response to outdoor temperature. 
\begin{figure}[h]
    \centering
    \includegraphics[width=0.7\textwidth, trim={0cm 0cm 0cm 0.5cm}, clip]{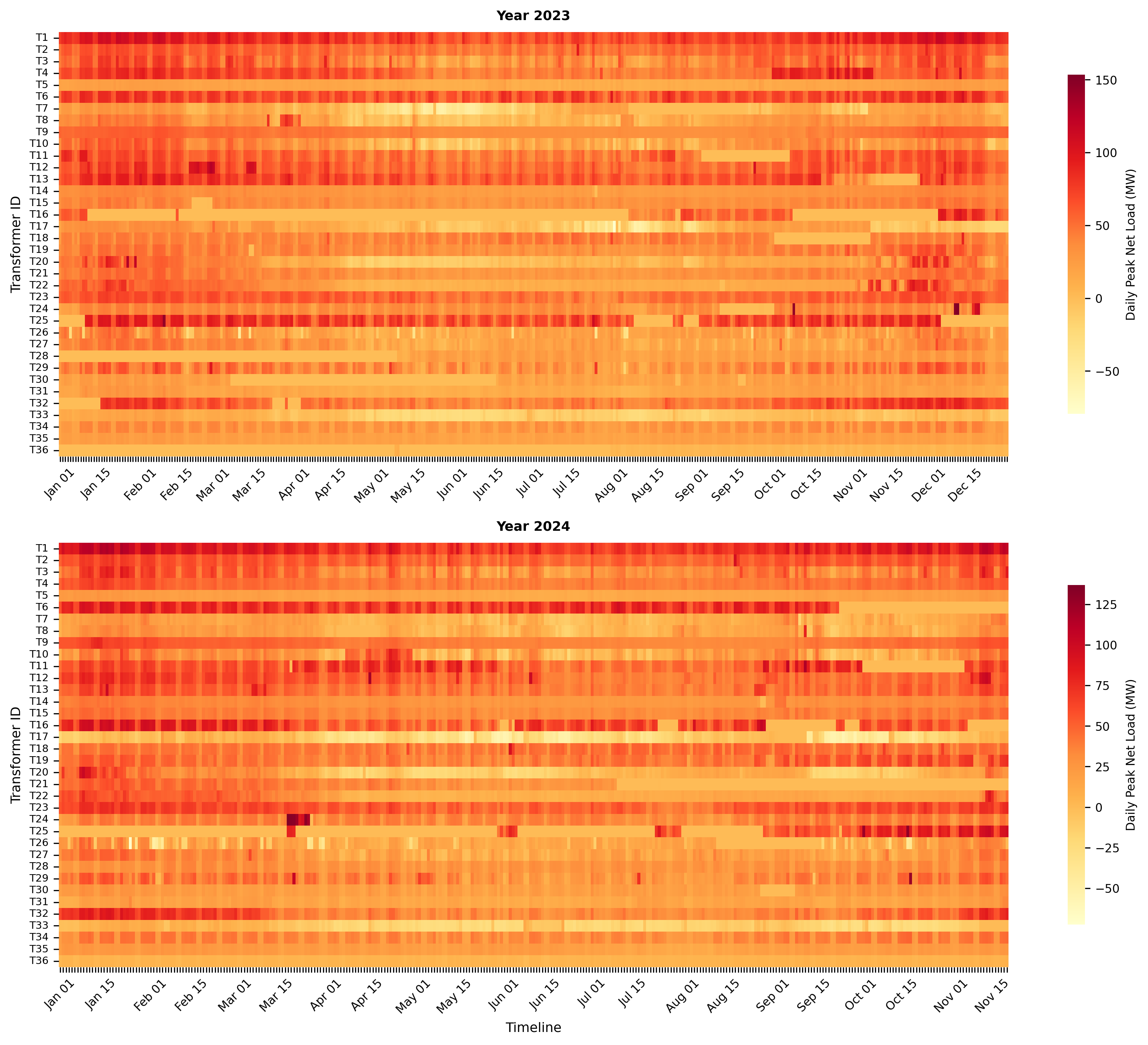}
    \caption{Transformers Daily Peak Net Load}
    \label{fig:transformers-peak-load}
\end{figure}
\paragraph{Transformers Specific Analysis} The two-year peak demand temporal distribution is presented in Figure~\ref{fig:transformers-peak-load}. At a high level, this reveals a cyclical, weather-dependent DSO grid infrastructure that transitions through distinct seasonal operational regimes. The winter peak regimes, spanning January to early March and and re-emerging from late October through December, are characterized by high peak demands. Conversely, during summer months (June to August), the demand shifts significantly towards low demand peaks spectrum, with net transformer loads dipping as low as -75MW. This widespread midday net load inversion proves that centralized PV generation back to the feeder actively outweighs summertime cooling demand. Looking from the broader perspective, we can clearly observe that comparison between two years peak demand distribution during late autumn is more significant in 2024 than in 2023, while the summer solar-driven load is more sustained and pronounced in 2024. Suggesting either year-over-year expansions in local rooftop solar capacity or higher frequency of clear sky, high irradiance days.

Looking closely, at the transformer level, the distribution is structurally distinct representing variety of operational groups. The transformers infrastructure can be categorized into three distinct archetypes: a sustained high-load baseline (e.g., \emph{T1-T6, T11-T13}; see also Figure~\ref{fig:transformers-landsteiermark-slps-gap-analysis}) that consistently maintains high peak demand stressing near 120-150MW in winter with low solar load activity; a weather sensitive transformers profiles (e.g., \emph{T19-T23}) characterized by seasonal volatility; and a low demand, slightly PV-dominated (e.g. \emph{T33-T36}) that shows consistent patterns throughout the years. Looking further into specific micro-level demands, the heatmap reveals localized seasonal exceptions to weather baselines, such as the isolated transformer \emph{T24} in mid-March 2024, which may be representative of a localized industrial test or feeder maintenance by pass or some sort of surrogation for demand response. Similarly, the sudden change in \emph{T6} demand, starting late September 2024 highlights structural shift in underlying localized demand unique to that specific node. 

The overall transformers specific analysis show an extremely varying degree of net load demand across the region. In particular, representative of heterogeneous demand cycles pertinent to the geography of the region. Conclusively, the evidence demonstrates that intelligent demand response is needed to ensure infrastructure stability and scalability. The high level seasonal synchronization driven by winter heating requirements and summer solar PV net load inversions operates concurrently with variations between individual transformers. There is a clear separation of distinct operational transformers nodes, hence the cluster specific learning approach, ranging from high-demand urban to weather sensitive areas, reveals that the underlying DSO infrastructure captures the high dimensional spatial heterogeneity and structure diversity inherent to the region. 

\begin{figure}[htbp]
    \centering
    \includegraphics[width=1\textwidth, trim={0cm 0cm 0cm 1cm}, clip]{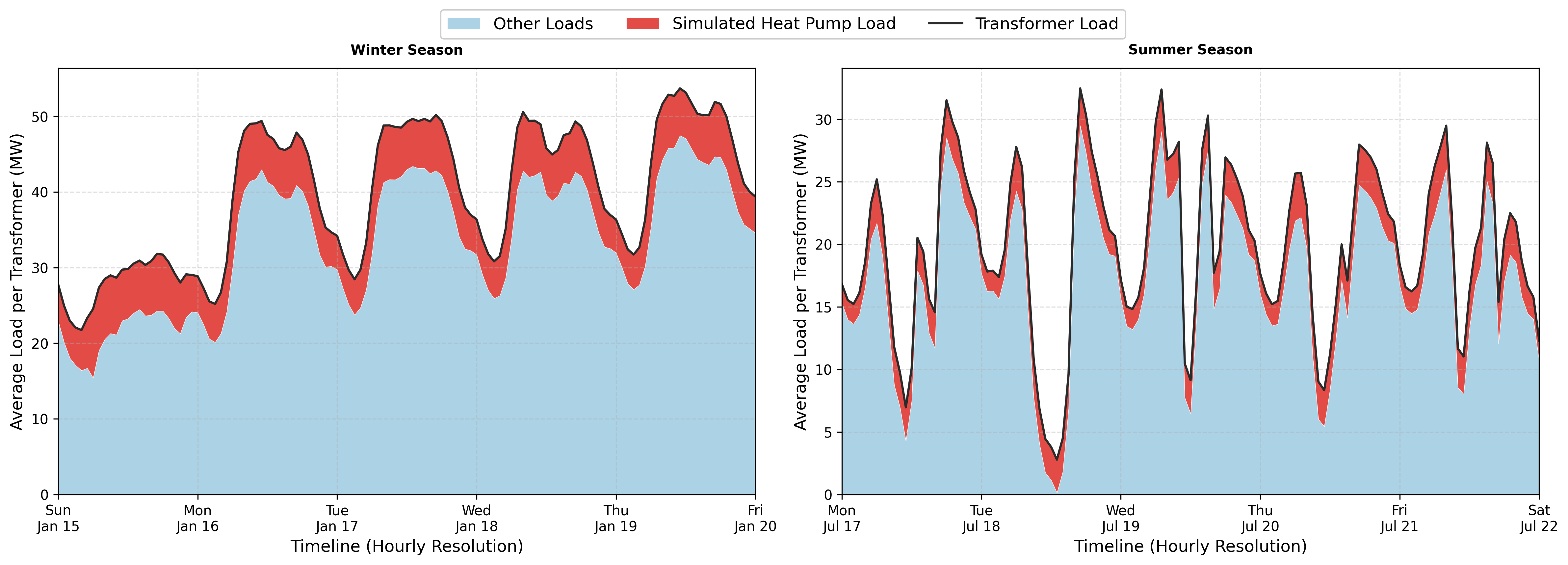}
    \caption{Seasonal contribution analysis of simulated heat pump electricity consumption relative to transformer net load}
    \label{fig:transf-heatpump-loads}
\end{figure}

\paragraph{Simulated Heat Pump Load Profiles} Recall that we treat load disaggregation to identify heat pump load profiles, whereas, all remaining sector loads are treated as ``Other Loads" (Equation~\ref{equ:modified-nilm}). Consequently, these heat pump loads are treated as the primary output target of the simulation framework (Section~\ref{subsec:simulation-building}). To better understand the performance of simulation strategy, the mean heat pump simulated loads across all 36 transformers is presented in Figure~\ref{fig:transf-heatpump-loads}. We can observe that the simulated loads closely follow the demand patterns of the transformers. Also seasonal variation is distinctive and represents significant demand shift between winter and summer seasons. In winter, the heat pump load increases and acting as primary driver, alongside other sectors loads, for the grid demand. This high winter demand also aligns with our previous transformers specific analysis which showed that urban situated transformers maintain high and year round load. Looking closely, during the warmest days of winter or late night hours when building thermal mass sustains heat, the heat pump load plunges as low as around 3MW average per transformer. Conversely, an inverse relationship can be seen during the summer season where these identical load magnitudes represent the peak demand. 

During the summer season, the simulated loads exhibit entirely different load characteristics compared to winter. Despite the high variations in net load, the underlying simulated load remains restricted with variations between 1MW and 2.5MW. Because space heating is complete inactive in July, the 1.5MW diurnal variance is driven exclusively by the baseline thermal energy required for DHW production. Remember, the DHW heat demand is simulated independently from the SH demand because of the known shares of DHW annual demand. This analysis also serves as a critical validation check that the simulated loads for heat pumps nearly approximate the real world scenarios. 

\begin{figure}[htbp]
    \centering
    \includegraphics[width=0.8\textwidth, trim={0cm 0cm 0cm 0cm}, clip]{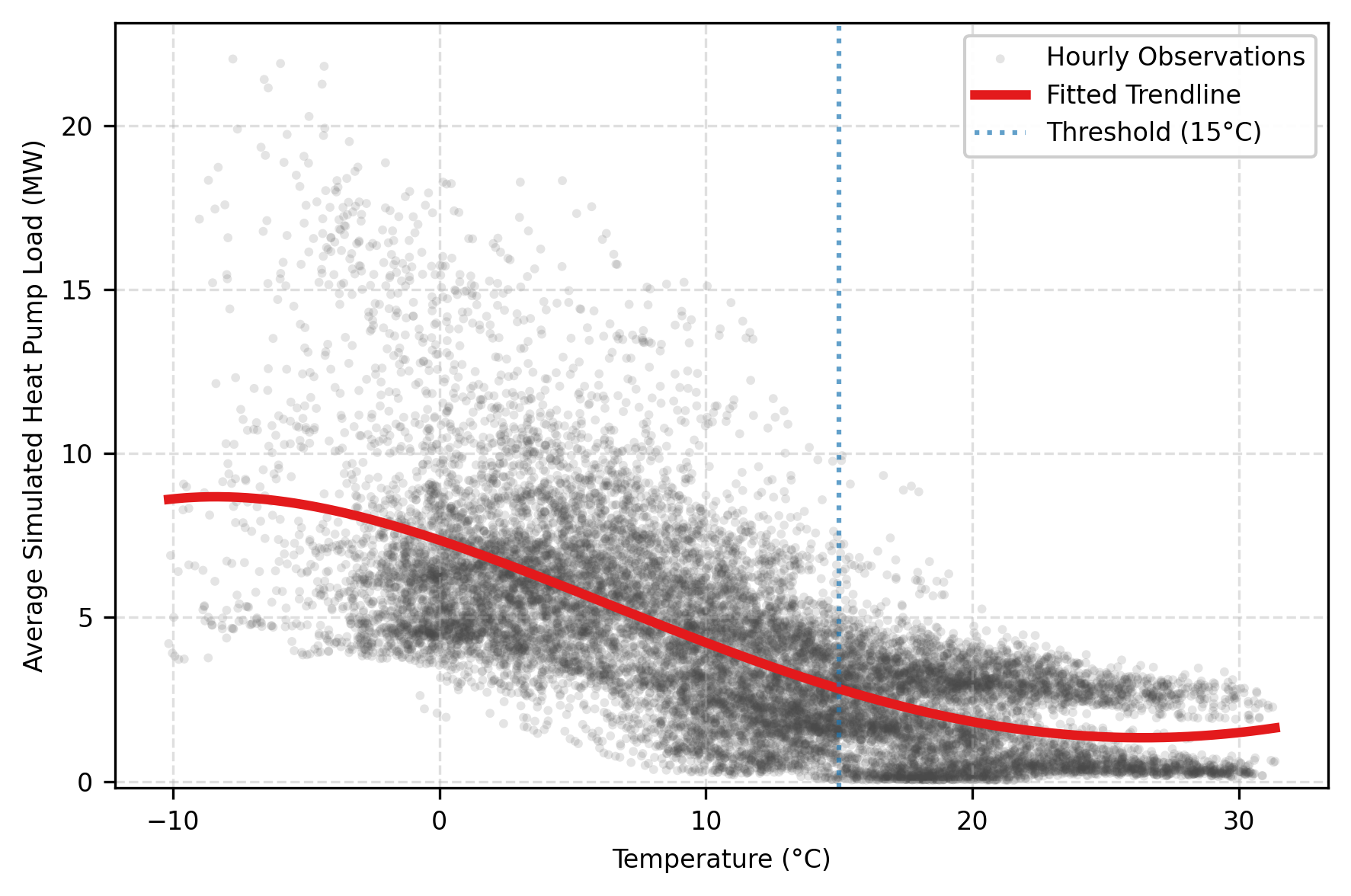}
    \caption{Mean heat pump load as a function of outdoor temperature}
    \label{fig:GAM-analysis}
\end{figure}
To further validate the simulated load profiles, we employ a Generalized Additive Modeling (GAM)~\cite{wood2025generalized, khamma2020generalized} approach to characterize the relationship between outdoor temperature and electrical heat pump demand. In general, GAM is suitable for capturing complex and non-linear thermodynamic relationships that classical linear models or even standard second order polynomial function fail to capture. In particular, GAM allows the response variable (in our case simulated heat pump demand) to be modeled as a sum of smooth non-linear functions of predictor variables. This is particularly useful for heat pump systems because electrical demand typically changes non-linearly with outdoor temperature~\cite{terry2023heat}. Figure~\ref{fig:GAM-analysis} illustrates such a non-linear relationship of mean heat pump load as a function of outdoor temperature. The fitted regression line shows that the relation transitions toward different seasonal regimes. Above $15^\circ$, the fitted curve flattens into a low demand regime between 1MW and 2.5MW, representing stable baseline where space heating is mostly inactive. As temperature drops below $15^\circ$, the curve present an upward trend, capturing the direct impact of dropping outdoor temperature. Additionally, the expansion of mean heat pump load demand in colder regimes highlights a mix use of building stocks under different sectors. 

In general, simulated heat pump loads demonstrate that the shape is similar to the net load profiles at the transformer level. While dataset $B$ and $T$ are independent, the transformers regional representation in terms of heat demand sequences is captured effectively through the simulation process. Furthermore, the seasonal effect on the heat demand across the region are evident and show distinct operational periods.

\subsection{Multi-modal Clusters Generation \& Transformers Assignment}
\label{subsec:results-cluster-generation-transf-assignment}
\begin{figure*}[t]
    \centering
    \includegraphics[width=1\textwidth, trim={0cm 0cm 0cm 0cm}, clip]{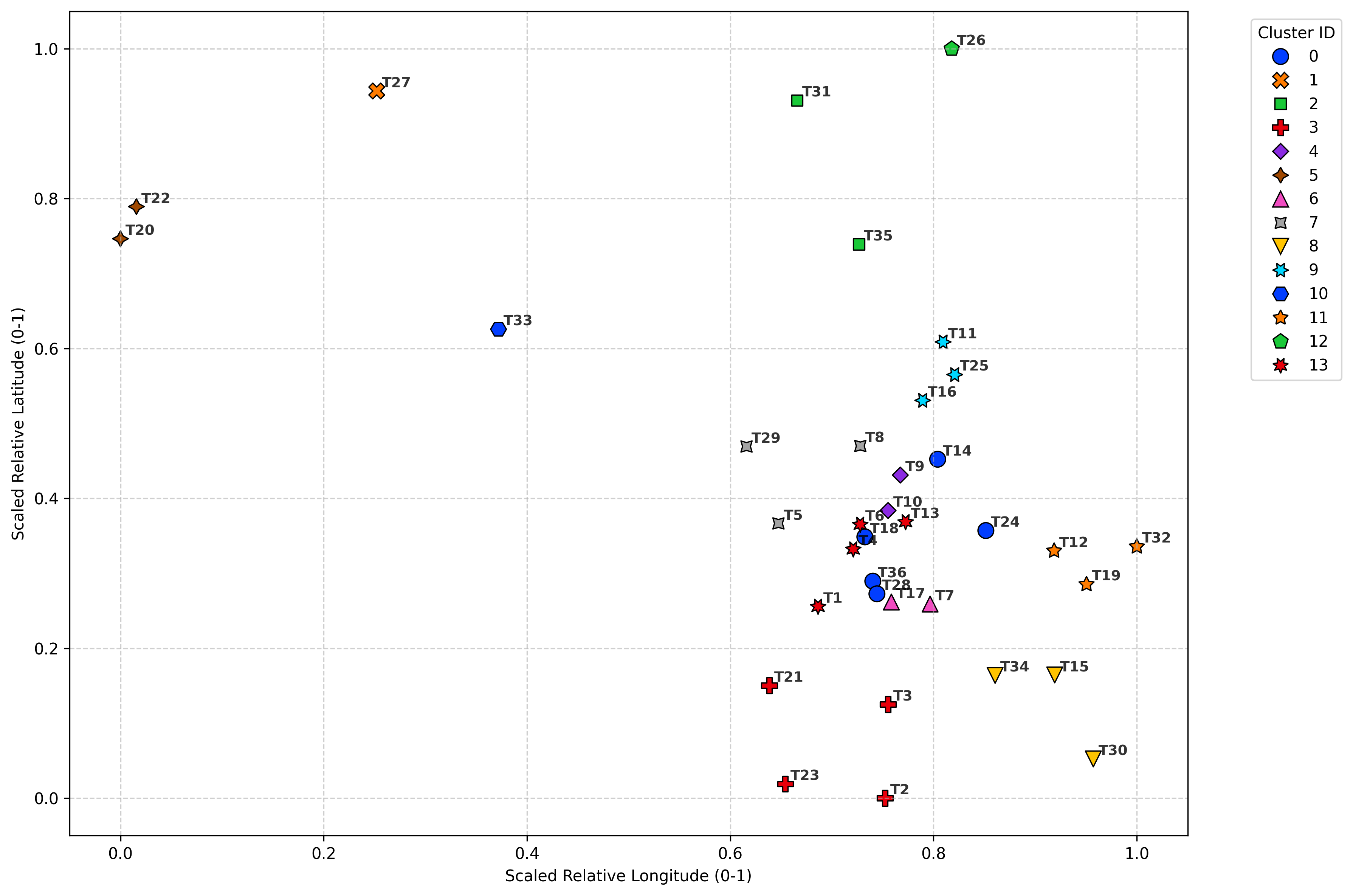}
    \caption{Geospatial Distribution Clustered Transformers}
    \label{fig:geospatial-dist-clustered-transformers-map}
\end{figure*}
 The spatial distribution of these clustered transformers is shown in Figure~\ref{fig:geospatial-dist-clustered-transformers-map} with geospatially masked coordinates (due to privacy reasons). The formed clusters provide insights into both the DSO infrastructure and localized proximity. Using the southeastern region (bottom-right corner) as a visual anchor, a clear macro-regional polarization becomes visible. Most of the transformers are concentrated within the eastern longitudinal region ($x \in \{0.6, 1.0\}$), forming a contiguous vertical corridor that represents dense urban or suburban areas. Moving toward the southern and southeastern region, this corridor presents varied spatial pattern, i.e., dense clusters to more loose installments of transformers. Conversely, the western and central longitudinal regions are characterized by extreme geographic sparsity, hosting only few transformers such as \emph{T20, T22, T27} and \emph{T33}. This structural drop in transformers placements indicates that demand in these areas is significantly lower than the eastern region. Topologically, this aligns with the regional terrain, as the western sector is predominantly hilly, sparsely populated, and represent minimal commercial or industrial activity as well as residential blocks. This geographical structure is strongly supported by our building stock gap analysis (see Figure~\ref{fig:transformers-landsteiermark-slps-gap-analysis}), which revealed that these transformers located in areas where significantly low number of building infrastructure (residential, commercial, industry) is present and consequently required higher scaling factors.

Importantly, this spatial distribution provides strong validation for incorporating multi-modal behavioral features into the clustering input space rather than relying only on hte coordinate-based proximity models. Through the central and northern areas of the eastern region, multiple distinct clusters overlap significantly. Because the clustering relies on multi-modal features space, the resulting transformer groups ensure that the downstream \seqseq modeling learns on structurally similar and cohesive temporal sequences and behavioral patterns.

\subsection{Disaggregation Performance --- Clusters Comparative Analysis}
\label{subsec:results-disggregation-performance}
\begin{figure*}[htbp]
    \centering
    \includegraphics[width=0.9\textwidth, trim={0cm 1cm 0cm 0cm}, clip]{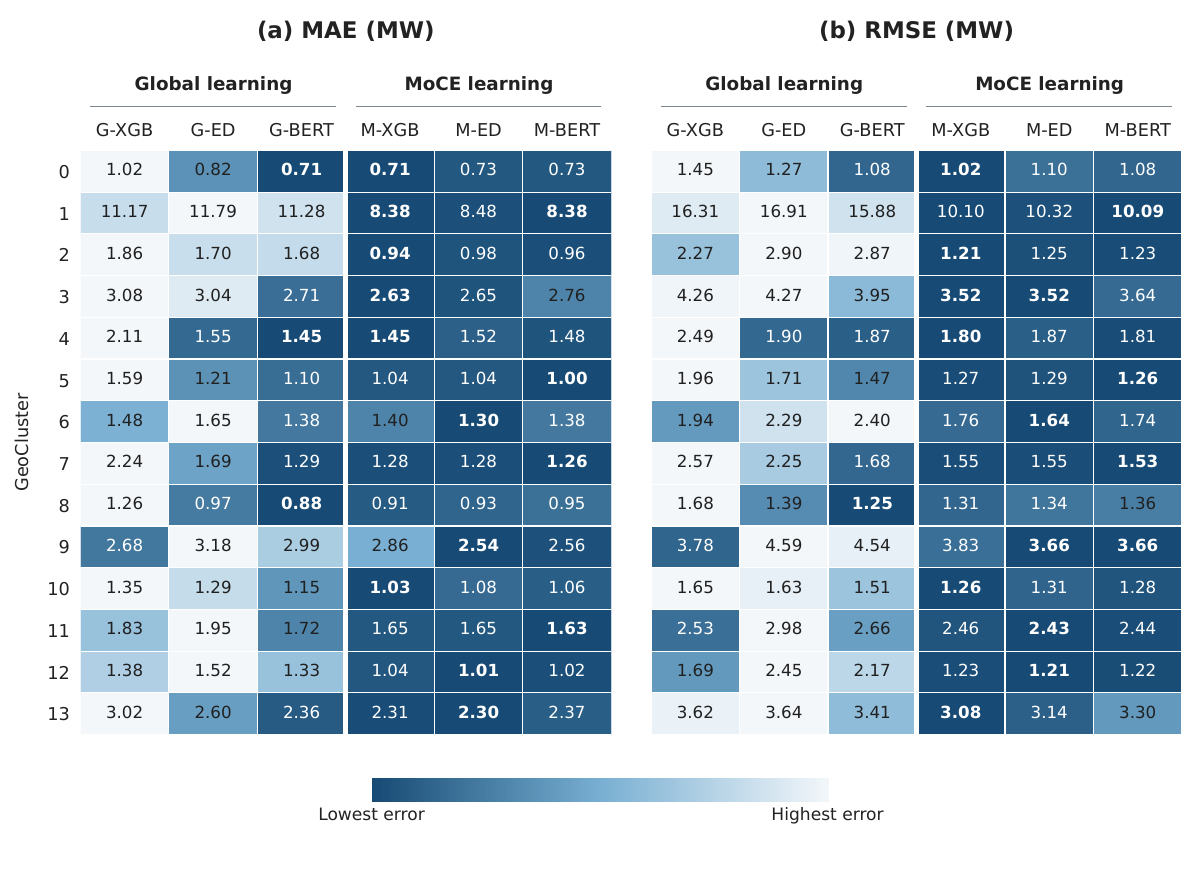}
    \caption{Comparative load disaggregation performance of globally
    trained and MoCE-based learning architectures across the 14
    GeoClusters in terms of (a) MAE and (b) RMSE.
    Colour intensity is normalized independently within each GeoCluster
    and metric.}
    \label{fig:absolute_performance_comparison}
\end{figure*}

Figure~\ref{fig:absolute_performance_comparison} compares the load disaggregation performance of the six modeling configurations across the GeoClusters. In 13 of the 14 GeoClusters 
, a \emph{MoCE}-based model achieves or shares the lowest MAE and RMSE, indicating that geographically and temporally specialized models generally outperform their globally trained counterparts. Among the clustered architectures, \MXGB{} achieves or shares the lowest MAE and RMSE in the largest number of GeoClusters, while \MED{} and \MBERT{} show comparable performances. The performance differences are noteworthy given the ``open-loop''~\cite{curcio2026load} nature of the disaggregation challenge. The complete numerical results for all four evaluation metrics (MAE, RMSE, \(R^2\), and NDE) are reported in the Appendix (Table~\ref{tab:disaggregation_performance_comparison}).

Among the globally trained models, \GBERT{} achieves lower MAE than both \GXGB{} and \GED{} in 12 of the 14 GeoClusters. However, the performance of all three global architectures varies across GeoClusters, with particularly large differences between global and clustered models in Clusters 1, 2, and 12. Pairwise comparisons between the corresponding global and clustered architectures show that \MXGB{} reduces both MAE and RMSE in 13 GeoClusters, while \MED{} achieves lower errors in both metrics in all 14 GeoClusters. The improvements observed across tree-based, recurrent, and Transformer-based architectures suggest that geographical and temporal specialization contributes to disaggregation performance independently of the choice of learning architecture.

The relative performance of the three expert architectures varies across GeoClusters. Across the six modeling configurations, \MXGB{} achieves or shares the lowest MAE and RMSE in six GeoClusters, while \MED{} achieves or shares the lowest MAE in four and RMSE in five GeoClusters. Similarly, \MBERT{} achieves or shares the lowest MAE and RMSE in four GeoClusters. The recurrent structure of \MED{} allows the model to represent temporal dependencies in heating demand within the 24-hour estimation window. In contrast, \MXGB{} captures nonlinear relationships between input features and heat pump electrical demand through tree-based partitioning, while \MBERT{} uses bidirectional self-attention to capture dependencies between observations within the input sequence. Although the tree-based architecture performs better in a larger number of GeoClusters, the absence of a consistently superior architecture across the study region suggests that model suitability depends, in part, on regional demand characteristics.

At the individual GeoCluster level, \MED{} achieves the lowest MAE in Clusters 6, 9, 12, and 13, and achieves or shares the lowest RMSE in Clusters 3, 6, 9, 11, and 12. Across the clusters where \MED{} achieves the lowest MAE, errors range from 1.01 MW in Cluster 12 to 2.54 MW in Cluster 9, with corresponding RMSE values of 1.21 MW and 3.66 MW. The largest absolute performance differences between global and clustered architectures are observed in Cluster 1, where \MXGB{} and \MBERT{} achieve an MAE of 8.38 MW, with corresponding RMSE values of 10.10 MW and 10.09 MW, compared with errors exceeding 11 MW and 15 MW, respectively, for all three global architectures. In Clusters 0, 2, and 4, \MXGB{} achieves the lowest RMSE, while sharing the lowest MAE with \GBERT{} in Clusters 0 and 4. These clusters are predominantly located in the eastern part of Styria (Figure~\ref{fig:geospatial-dist-clustered-transformers-map}). Given their residential composition, recurring household consumption patterns may partly explain the performance of \MXGB{}, whose tree-based structure captures nonlinear relationships between temporal indicators, outdoor temperature, and transformer net load.

The comparison between \GBERT{} and \MBERT{} allows the effect of spatiotemporal specialization to be examined within the same attention-based architecture. Although \GBERT{} performs competitively among the global models, achieving the lowest MAE and RMSE in Cluster 8, its integration within \emph{MoCE} generally reduces estimation errors, particularly RMSE. Among the six modeling configurations, \MBERT{} achieves the lowest MAE and RMSE in Clusters 5 and 7. Cluster 5, located in western Styria and comprising transformers T20 and T22, records an MAE of 1.00 MW and an RMSE of 1.26 MW. In Cluster 7, \MBERT{} achieves an MAE of 1.26 MW and an RMSE of 1.53 MW, compared with 1.29 MW and 1.68 MW, respectively, for \GBERT{}. These results show that the greater architectural complexity of BERT4NILM does not consistently yield lower estimation errors than the tree-based or recurrent architectures. The comparable performance of \MXGB{}, \MED{}, and \MBERT{} suggests that the engineered input features contain predictive information that can be captured through different learning mechanisms.
\begin{figure}[htbp]
    \centering
    \includegraphics[width=0.5\linewidth]{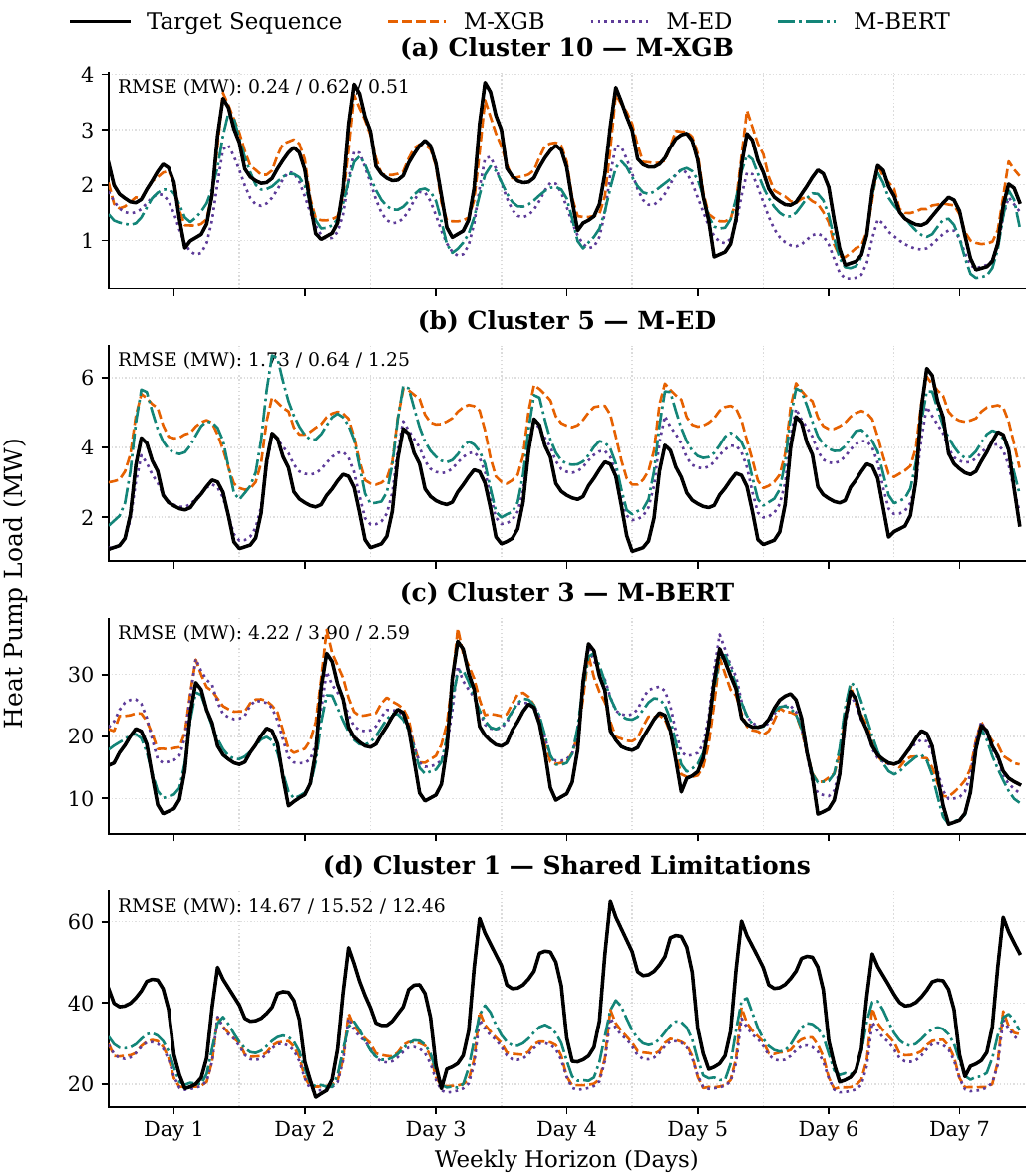}
    \caption{Continuous disaggregated heat pump load profiles over seven-day periods. The reported RMSE values correspond to 
    the weekly sequences.}
    \label{fig:1week-continuos-profile}
\end{figure}

Figure~\ref{fig:1week-continuos-profile} presents weekly disaggregated heat pump load profiles for the three \emph{MoCE}'s. In Cluster 10, \MXGB{} closely follows the reference load profile, capturing the morning increase and subsequent decline in heating demand with a weekly RMSE of 0.24 MW. Over the same period, \MED{} and \MBERT{} tend to underestimate peak demand. In Cluster 5, \MED{} better reproduces the magnitude and temporal variation of heat pump demand, achieving an RMSE of 0.64 MW, compared with 1.73 MW and 1.25 MW for \MXGB{} and \MBERT{}, respectively. In Cluster 3, \MBERT{} more closely follows the target load profile, particularly during periods of elevated heating demand, with an RMSE of 2.59 MW. These examples show that the ability to reproduce demand fluctuations, peak magnitudes, and temporal load patterns varies across architectures and GeoClusters.

Cluster 1 shows a limitation common to all three architectures, with substantially higher estimation errors during the selected weekly sequence. Despite differences in their learning mechanisms, all three models encounter difficulties in reproducing the reference load profile. This observation reflects a potential limitation of ``open-loop''~\cite{curcio2026load} disaggregation, where indoor temperatures, thermostat settings, and occupant behaviour remain unobserved. The models must therefore estimate heat pump electrical demand from transformer net load, outdoor temperature, and other available contextual features without explicit knowledge of building thermal states or heating system controls. Although the aggregate performance results support the benefits of spatiotemporal specialization, the weekly profiles suggest that architectural selection alone may not overcome the limited observability of the underlying thermal and operational processes. 

\begin{figure}[htbp]
    \centering
    \includegraphics[width=1\textwidth]{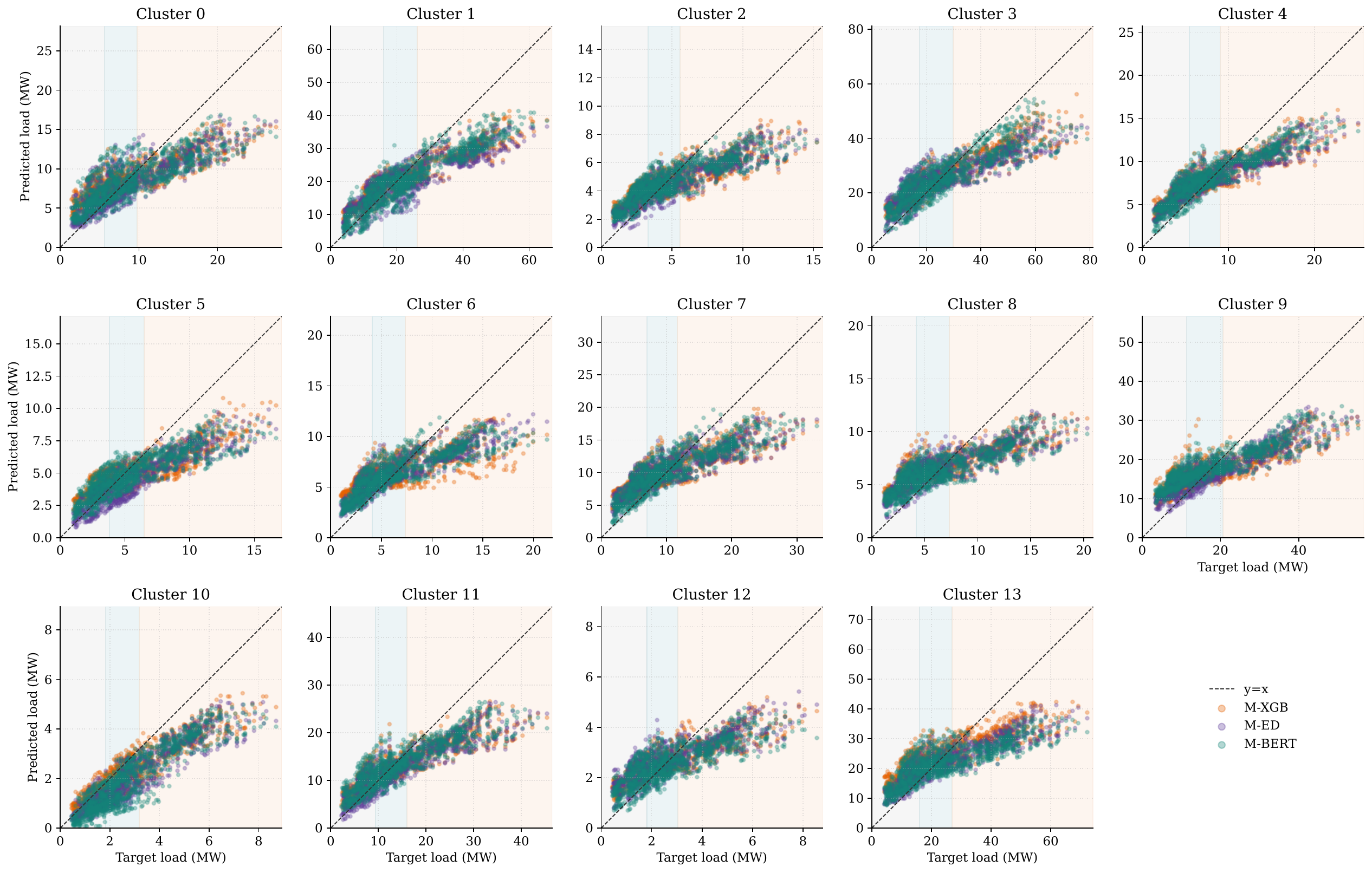}
    \caption{Multi-cluster Scatter Matrix}
    \label{fig:clusters-scatter-plot}
\end{figure}
Figure~\ref{fig:clusters-scatter-plot} presents a scatter matrix analysis of the three \emph{MoCE}-based architectures across the low, medium, and high demand regimes of all 14 GeoClusters. In the low-demand (grey shading) and medium-demand regimes (blue shading), predictions from \MXGB{}, \MED{}, and \MBERT{} generally exhibit closer alignment with the reference line ($y=x$). As demand increases (red shading), all three architectures exhibit greater deviations from the reference line, with a tendency to underestimate peak loads. This characteristic saturation effect persists despite the fundamentally different learning mechanisms of the three architectures, suggesting a shared limitation rather than an architecture-specific deficiency. This behaviour is consistent with the observability constraints of ``open-loop'' disaggregation, where feature spaces predominantly characterized by aggregate net load, weather information, and temporal indicators provide limited information for resolving extreme behind-the-meter demand fluctuations.

\section{Discussion \& Limitations}  
\label{sec:discussion}


From a broader energy systems perspective, the findings highlight the need to coordinate building renovation, heating electrification, and distribution-grid planning. While recent improvements in building energy performance reflect the progress of building regulations and technological transitions~\cite{heidenthaler2022building}, the persistence of high-demand regions calls for spatially targeted interventions. Reducing thermal demand and electrifying the remaining demand should be regarded as complementary objectives, particularly because heat pump electrical demand depends not only on building thermal characteristics but also on device efficiency and operating conditions~\cite{staffell2012review,protopapadaki2017heat}. Without such coordination, heating electrification may inadvertently shift local energy system constraints from the thermal sector to the electricity network, intensifying coincident transformer-level peak demands~\cite{thormann2020evaluation,damianakis2023assessing}. In this context, the proposed \emph{MoCE} framework provides a data-driven means of incorporating regional heterogeneity into transformer-level load disaggregation. Its hierarchical configuration allows different learning architectures to operate within comparatively homogeneous spatiotemporal subspaces rather than imposing a universal mapping across geographically diverse transformers. The observed performance improvements over global learning suggest that such specialization is particularly relevant when disaggregating highly composite load profiles. Transformer-level heat pump estimates could therefore provide an additional evidence layer for identifying emerging electrified-heating hotspots and spatially prioritizing grid reinforcement, renovation measures, and demand-response strategies~\cite{gupta2021spatial}. However, the considerable proportion of buildings with unclassified construction periods ($22.94\%$) in certain Alpine districts represents a policy blind spot, limiting the identification of renovation priorities and introducing additional uncertainty into regional energy demand assessments.

Regarding the limitations, the reference heat pump load profiles are derived from the \emph{demandlib} simulation package and COP time series adapted from the \emph{when2heat} study, introducing inherent synthetic data biases. Standardized thermal demand profiles and generalized COP formulations may not fully represent building-specific thermodynamic behavior, operational fluctuations, or localized microclimatic conditions. Although integrating empirical building-stock characteristics, renovation rates, insulation quality, and localized climatic indicators provides physically informed constraints on the simulated profiles, these measures cannot substitute for independently metered heat pump consumption. Furthermore, the independent acquisition of building-stock and transformer datasets introduces potential spatial discrepancies between the delineated transformer territories and actual DSO service areas. These limitations, compounded by privacy- and security-driven restrictions on granular data acquisition, further challenges the observability constraints inherent to the ``open-loop'' disaggregation problem~\cite{curcio2026load}. Future validation against measured heat pump demand, improved administrative building registries, and more accurately delineated transformer service territories would therefore strengthen the applicability of the proposed \emph{MoCE} framework and its relevance to regional distribution-grid planning~\cite{thormann2020evaluation}.

\section{Conclusion}
\label{sec:conclusion}

This work first presents an in-depth spatiotemporal analysis of heating demand across Styria’s building stock, showing a systematic reduction in specific heating demand over successive construction eras alongside persistent regional disparities. While post-2000 building cohorts exhibit increasingly standardized low-energy profiles and greater heat pump adoption, the historical building stock, particularly in Alpine regions, retains pronounced thermal demand heterogeneity. These findings establish the rationale for regionally specialized load disaggregation. Second, this work addresses the unavailability of behind-the-meter measurements through an end-to-end framework that integrates building structural attributes, geospatial information, transformer customer structures, and weather data to simulate representative heat pump electrical loads. Based on this integration, the proposed Mixture of Clustered Experts (\emph{MoCE}) framework combines geographical partitioning with temporal demand clustering to specialize learning across regional demand characteristics. Three learning architectures, namely XGBoost, LSTM-based Encoder--Decoder, and adapted BERT4NILM, are evaluated across 14 GeoClusters comprising 36 transformers against their globally trained counterparts using forward-chaining cross-validation. The results show that \emph{MoCE}-based models achieve or share the lowest MAE and RMSE in 13 of the 14 GeoClusters. Notably, clustered Encoder--Decoder and XGBoost reduce both absolute error metrics relative to their global counterparts in 14 and 13 GeoClusters, respectively. Beyond reducing estimation errors, regional specialization enables all three expert architectures to capture a meaningful proportion of heating demand variability across the entire study region, including regions where global models fail to adequately represent localized demand characteristics. These findings suggest that the benefits of spatiotemporal transformers clustering extend beyond the choice of learning architecture. Ultimately, the proposed framework provides DSOs with a scalable, privacy-preserving approach to estimating decentralized heat pump demand, supporting regional heating electrification assessment, demand-side management, and distribution-grid planning.
\section*{CRediT Authorship Contribution Statement}

\textbf{Adil Mukhtar:} Conceptualization, Methodology, Data curation, Formal analysis, Investigation, Validation, Visualization, Writing – original draft, Writing – review \& editing, Supervision. 
\textbf{Thomas Schneidergruber:} Visualization, Formal Analysis, Writing – review \& editing. 
\textbf{Florian Sebastian Kienhoefer:} Data Curation, Writing – review \& editing. 
\textbf{Felix C. A. Auer:} Data Curation, Writing – review \& editing. 
\textbf{Thomas Klatzer:} Data Curation, Writing – review \& editing. 
\textbf{Johannes Scholz:} Supervision, Writing – review \& editing. 
\textbf{Gerald Schweiger:} Supervision, Project administration, Writing – review \& editing, Funding acquisition.

\section*{Declaration of Competing Interest}
The authors declare that they have no known competing financial interests or personal relationships that could have appeared to influence the work reported in this paper.

\section*{Data Availability}
The data is confidential. 

\section*{Acknowledgements}
The research leading to these results was conducted within the project iKlimet (project number 910627), funded by the Austrian Research Promotion Agency (FFG). We further acknowledge Energienetze Steiermark and Energie Agentur Steiermark for providing the data sources. 

\bibliographystyle{plainnat}
\appendix
\section{Supplementary Details on the Heat Pump Load Simulation Framework}
\label{app:simulation-methodology}

This appendix provides the supplementary mathematical formulations, profile standardization procedures, and building-level parameterization underlying the simulation framework introduced in Section~\ref{sec:data-harmonization-sim-framework}.

\subsection{Thermal Demand Modeling using demandlib}
\label{app:demandlib}

\emph{demandlib}, developed within the Open Energy Modelling Framework (oemof)~\cite{krien_uwe_2025_15181364}, provides standardized methods for generating electricity and thermal demand profiles across different consumption sectors. The thermal demand simulation follows a deterministic formulation that relates outdoor temperature variations to hourly energy demand while accounting for building thermal characteristics and representative consumer behavior.

To account for thermal inertia, an adjusted temperature $\theta$ is calculated using a geometrically weighted series of current and historical daily mean outdoor temperatures:

\begin{equation}
    \theta =
    \frac{
        T_t + 0.5T_{t-1} + 0.25T_{t-2} + 0.125T_{t-3}
    }{
        1 + 0.5 + 0.25 + 0.125
    },
    \label{eq:adjusted-temperature}
\end{equation}

where $T_t$ denotes the daily mean outdoor temperature for day $t$. The adjusted temperature serves as the input to a four-parameter sigmoid function describing the temperature-dependent thermal demand:

\begin{equation}
    h(\theta) =
    \frac{A}{
        1 + \left(\frac{B}{\theta-\theta_0}\right)^C
    } + D,
    \label{eq:demandlib-sigmoid}
\end{equation}

where $A$, $B$, $C$, and $D$ are profile-specific regression coefficients governing the amplitude, shape, steepness, and base-load component of the temperature-dependent demand function, respectively, and $\theta_0$ denotes the reference temperature.

The characteristic demand value is subsequently modulated using a weekday-specific factor $F$ and an hourly distribution factor $SF$, incorporating recurring temporal demand characteristics such as morning peaks and night setbacks. The resulting demand is scaled by a customer-specific value $KW$:

\begin{equation}
    Q_{\mathrm{day}}(\theta)
    =
    KW \cdot h(\theta) \cdot F \cdot SF.
    \label{eq:demandlib-thermal-demand}
\end{equation}

The customer-specific scaling parameter is determined according to the assigned SLP and annual thermal demand. The underlying BDEW classifications, implemented within \emph{demandlib}, are summarized in Table~\ref{tab:bdew-slp-types}.

\begin{table}[htbp]
    \centering
    \caption{BDEW Heat Load Profile Classifications}
    \label{tab:bdew-slp-types}
    \begin{tabular}{ll}
        \toprule
        \textbf{SLP} & \textbf{Description} \\
        \midrule
        EFH & Single-family house \\
        MFH & Multi-family house \\
        GMK & Metal and automotive \\
        GHA & Retail and wholesale \\
        GKO & Local authorities, credit institutions and insurance companies \\
        GBD & Other operational services \\
        GGA & Restaurants \\
        GBH & Accommodation \\
        GWA & Laundries and dry cleaning \\
        GGB & Horticulture \\
        GBA & Bakery \\
        GPD & Paper and printing \\
        GMF & Household-like business enterprises \\
        GHD & Total load profile (Business, Commerce, and Services) \\
        \bottomrule
    \end{tabular}
\end{table}

Each profile classification provides a representative thermal demand characteristic associated with its respective building usage or economic sector. Further implementation details are available in the \emph{demandlib} documentation\footnote{\url{https://demandlib.readthedocs.io/en/latest/bdew.html}}.

\subsection{BDEW Profiles and Standardization Scheme}
\label{app:slp-standardization}

The standardization of SLPs establishes a common representation between building usage classifications in source $B$ and DSO-specific customer classifications in source $C$. The mapping is formulated as

\begin{equation}
    B \longrightarrow BDEW_{\mathrm{SLPs}}
    \longleftarrow C,
\end{equation}

where the assignments follow a descriptive inference logic based on functional equivalence between the respective categories.

For source $B$, the primary building usage attribute (\emph{main\_use}) is selected as the determinant of SLP assignment. Although the secondary attribute (\emph{usages}) provides multi-label information for mixed-use buildings, the annual thermal demand is recorded as a single building-level quantity. Assigning separate demand profiles to individual functional units would therefore require additional assumptions regarding their respective energy demand shares. The primary usage classification provides a necessary single-label approximation for matching the building to its representative BDEW profile.

Residential building categories are mapped to EFH or MFH profiles according to their principal usage. Office and administrative buildings are assigned to GKO, while facilities such as churches, educational institutions, and healthcare centers are represented using the aggregated GHD classification. Production and industrial facilities are similarly mapped to GHD in the absence of a dedicated industrial profile. While these mappings cannot fully reproduce sector-specific operational patterns, the simulated profiles retain the annual thermal demand values recorded for the respective buildings, thereby constraining their total energy demand.

For source $C$, DSO-specific household profiles, including H0, HA, and HF, are mapped to the corresponding residential EFH or MFH classifications. General commercial profiles (G2--G6), agricultural profiles (L1--L2), and relevant operational service categories are mapped to GHD. Storage-specific profiles associated with domestic hot water demand (ULA and ULB) are mapped to the corresponding residential categories, whereas public lighting profiles are associated with GKO as a proxy for municipal service loads.

\begin{figure}[htbp]
    \centering
    \includegraphics[width=1\textwidth, trim={0cm 0cm 0cm 0cm}, clip]{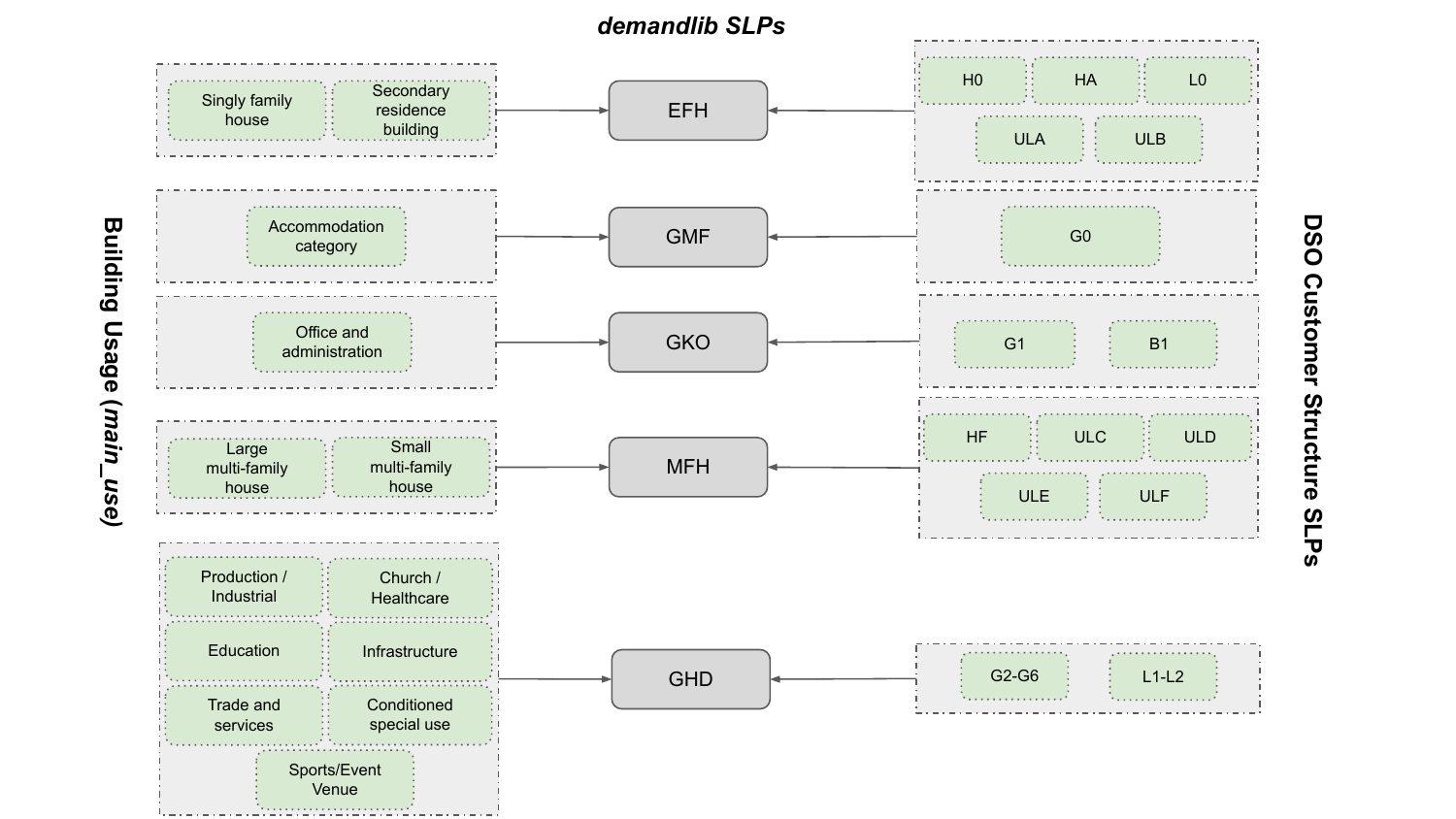}
    \caption{Standardization Scheme for Building Usage and Customer SLP Classifications into BDEW Heat Load Profiles}
    \label{fig:slps-standardization-scheme}
\end{figure}

The complete one-to-one and many-to-one mapping scheme is illustrated in Figure~\ref{fig:slps-standardization-scheme}.

The harmonized classifications facilitate the identification of discrepancies between simulated buildings and the customer structure recorded for each transformer. The subsequent SLP-based upscaling assumes that profiles within identical standardized categories exhibit sufficiently comparable temporal demand characteristics. Consequently, the available simulated profiles serve as representative templates for customer groups that are underrepresented in the spatially integrated building stock.

\subsection{Heat Pump Load Profile Simulation}
\label{app:heat-pump-simulation}

Let $\mathcal{T}=\{t_1,\ldots,t_N\}$ denote the set of transformers, and let $\mathcal{B}_n$ denote the buildings associated with transformer $t_n$. Each building $B_{k,n}\in\mathcal{B}_n$ is assigned an SLP category $s\in\mathcal{S}$ and characterized by parameters derived from its geographical location, construction and renovation history, and heating system characteristics.

\subsubsection{Building-Level Parameterization}

\paragraph{Wind Exposure Function ($W_c$).}

Wind exposure is represented by a binary classification determined by the transformer location $L_n$:

\begin{equation}
    W_c(L_n) =
    \begin{cases}
        1, & L_n \in \mathcal{W}_{\mathrm{windy}},\\
        0, & \text{otherwise}.
    \end{cases}
    \label{eq:wind-exposure}
\end{equation}

\paragraph{Building Efficiency Class Function ($B_c$).}

The thermal efficiency class is inferred from the building usage category $U$, renovation status $R$, and effective construction or renovation year:

\begin{equation}
    Y_{\mathrm{eff}}
    =
    \max(Y_{\mathrm{construction}},Y_{\mathrm{renovation}}).
\end{equation}

The corresponding building efficiency class is defined as

\begin{equation}
    B_c(U,Y_{\mathrm{eff}},R)=
    \begin{cases}
        f_{\mathrm{res}}(Y_{\mathrm{eff}},R),
        & U\in\{\mathrm{EFH},\mathrm{MFH}\},\\
        0,
        & U\in\{\mathrm{GHD},\mathrm{GKO},\mathrm{GMF}\}.
    \end{cases}
    \label{eq:building-efficiency-class}
\end{equation}

For residential buildings, the mapping function $f_{\mathrm{res}}$ follows the classification summarized in Table~\ref{tab:simulation-efficiency-classes}.

\begin{table}[htbp]
    \centering
    \caption{Residential Building Efficiency Classes Adopted for Thermal Demand Simulation}
    \label{tab:simulation-efficiency-classes}
    \begin{tabular}{cll}
        \toprule
        \textbf{Class} & \textbf{Efficiency Category} & \textbf{Assignment Criterion}\\
        \midrule
        1 & High efficiency &
        Fully renovated or $Y_{\mathrm{eff}}>2010$\\
        2 & Modern standard &
        $1990<Y_{\mathrm{eff}}\leq2010$\\
        3 & Moderate efficiency &
        $1970<Y_{\mathrm{eff}}\leq1990$\\
        4 & Poor efficiency &
        $1950<Y_{\mathrm{eff}}\leq1970$\\
        5 & Historic / very poor &
        $Y_{\mathrm{eff}}\leq1950$\\
        \bottomrule
    \end{tabular}
\end{table}

The comprehensively renovated status takes precedence over the year-based classification. Commercial and industrial categories considered in Equation~\ref{eq:building-efficiency-class} are assigned a baseline efficiency class of zero.

\paragraph{Heat Emission System Function ($S_{\mathrm{sys}}$).}

The heat emission system is inferred from the construction and renovation history of the building:

\begin{equation}
    S_{\mathrm{sys}}=
    \begin{cases}
        \text{floor heating},
        & Y_{\mathrm{construction}}>2000
        \lor Y_{\mathrm{renovation}}>2005,\\
        \text{radiator},
        & \text{otherwise}.
    \end{cases}
    \label{eq:heat-emission-system}
\end{equation}

These classifications represent simulation assumptions rather than independently verified measurements of individual building envelopes or heat emission systems.

\subsubsection{Building-Level Thermal and Electrical Demand}

For each building $B_{k,n}$, the hourly thermal demand is generated by scaling the normalized SH and DHW profiles according to their corresponding annual demand values:

\begin{equation}
    Q_{k,n}^{SH}(t)=
    \Phi_{s,SH}
    (t,T,B_c,W_c)
    \cdot E_{k,n}^{SH},
    \label{eq:space-heating-simulation}
\end{equation}

\begin{equation}
    Q_{k,n}^{DHW}(t)=
    \Phi_{s,DHW}
    (t,T,B_c,W_c)
    \cdot E_{k,n}^{DHW},
    \label{eq:dhw-simulation}
\end{equation}

where $\Phi_{s,SH}$ and $\Phi_{s,DHW}$ denote the normalized thermal demand profiles corresponding to the assigned SLP category, and $E_{k,n}^{SH}$ and $E_{k,n}^{DHW}$ represent the respective annual thermal demand quantities.

The total thermal demand is expressed as

\begin{equation}
    Q_{k,n}(t)=
    Q_{k,n}^{SH}(t)+Q_{k,n}^{DHW}(t).
    \label{eq:total-building-thermal-demand}
\end{equation}

The thermal demand is subsequently converted into electrical demand using the corresponding time-dependent COP derived from the \emph{when2heat} study~\cite{ruhnau2019time}:

\begin{equation}
    P_{k,n}(t)=
    \frac{Q_{k,n}(t)}{\eta_{hp_k}(t)},
    \qquad
    hp_k\in
    \{\mathrm{ASHP},\mathrm{GSHP},\mathrm{WSHP}\}.
    \label{eq:building-electrical-load-appendix}
\end{equation}

The resulting profiles account for variations in annual building-level thermal demand, standardized usage patterns, climatic conditions, and heat pump technology-specific performance.

\subsubsection{Transformer-Level Aggregation}

For each transformer $n$ and standardized SLP category $s$, the corresponding electrical heat pump demand is obtained by aggregating the simulated building-level profiles:

\begin{equation}
    P_{n,s}(t)=
    \sum_{B_{k,n}\in\mathcal{B}_{n,s}}
    P_{k,n}(t),
    \label{eq:slp-level-aggregation}
\end{equation}

where $\mathcal{B}_{n,s}\subseteq\mathcal{B}_n$ denotes the subset of buildings assigned to SLP category $s$.

The SLP-specific scaling factors $\omega_{n,s}$ derived from the harmonized building-stock and customer structure datasets are subsequently applied to the aggregated profiles. The final transformer-level electrical heat pump demand is therefore given by

\begin{equation}
    P_{\mathrm{total},n}(t)=
    \sum_{s\in\mathcal{S}}
    \omega_{n,s}P_{n,s}(t).
    \label{eq:transformer-load-aggregation-appendix}
\end{equation}

These aggregated hourly profiles constitute the simulated reference sequences used in the downstream load disaggregation experiments. The assumptions and uncertainty associated with the SLP-based upscaling are discussed in Section~\ref{subsec:transformer-aggregation-upscaling}.

\begin{table}[htbp]
\centering
\caption{Load Disaggregation Performance Comparison across GeoClusters:
Global Learning versus Mixture of Clustered Experts (MoCE)}
\label{tab:disaggregation_performance_comparison}

\renewcommand{\arraystretch}{1.35}
\setlength{\tabcolsep}{3.5pt}

\resizebox{\linewidth}{!}{%
\begin{tabular}{l*{24}{c}}
\toprule

\textbf{Metric}
& \multicolumn{6}{c}{\textbf{MAE (MW)}}
& \multicolumn{6}{c}{\textbf{RMSE (MW)}}
& \multicolumn{6}{c}{\textbf{$R^2$}}
& \multicolumn{6}{c}{\textbf{NDE}} \\

\cmidrule(lr){2-7}
\cmidrule(lr){8-13}
\cmidrule(lr){14-19}
\cmidrule(lr){20-25}

\textbf{Model}
& \textbf{\GXGB} & \textbf{\GED} & \textbf{\GBERT}
& \textbf{\MXGB} & \textbf{\MED} & \textbf{\MBERT}
& \textbf{\GXGB} & \textbf{\GED} & \textbf{\GBERT}
& \textbf{\MXGB} & \textbf{\MED} & \textbf{\MBERT}
& \textbf{\GXGB} & \textbf{\GED} & \textbf{\GBERT}
& \textbf{\MXGB} & \textbf{\MED} & \textbf{\MBERT}
& \textbf{\GXGB} & \textbf{\GED} & \textbf{\GBERT}
& \textbf{\MXGB} & \textbf{\MED} & \textbf{\MBERT} \\

\midrule

\textbf{Cluster 0}
& $1.02 \pm 0.07$
& $0.82 \pm 0.11$
& \best{$0.71 \pm 0.15$}
& \best{$0.71 \pm 0.13$}
& $0.73 \pm 0.18$
& $0.73 \pm 0.16$
& $1.45 \pm 0.11$
& $1.27 \pm 0.20$
& $1.08 \pm 0.27$
& \best{$1.02 \pm 0.28$}
& $1.10 \pm 0.31$
& $1.08 \pm 0.28$
& $0.12 \pm 0.41$
& $0.34 \pm 0.33$
& $0.56 \pm 0.10$
& \best{$0.61 \pm 0.11$}
& $0.54 \pm 0.17$
& $0.54 \pm 0.18$
& $0.60 \pm 0.33$
& $0.45 \pm 0.25$
& $0.29 \pm 0.10$
& \best{$0.27 \pm 0.10$}
& $0.31 \pm 0.14$
& $0.31 \pm 0.15$ \\

\textbf{Cluster 1}
& $11.17 \pm 4.73$
& $11.79 \pm 4.09$
& $11.28 \pm 4.11$
& \best{$8.38 \pm 2.23$}
& $8.48 \pm 1.97$
& \best{$8.38 \pm 2.27$}
& $16.31 \pm 5.57$
& $16.91 \pm 4.09$
& $15.88 \pm 4.27$
& $10.10 \pm 2.90$
& $10.32 \pm 2.74$
& \best{$10.09 \pm 2.77$}
& $-0.24 \pm 0.59$
& $-0.42 \pm 0.77$
& $-0.26 \pm 0.76$
& \best{$0.53 \pm 0.14$}
& $0.52 \pm 0.08$
& \best{$0.53 \pm 0.15$}
& $0.49 \pm 0.04$
& $0.56 \pm 0.09$
& $0.49 \pm 0.09$
& \best{$0.22 \pm 0.10$}
& \best{$0.22 \pm 0.08$}
& \best{$0.22 \pm 0.11$} \\

\textbf{Cluster 2}
& $1.86 \pm 0.28$
& $1.70 \pm 0.32$
& $1.68 \pm 0.26$
& \best{$0.94 \pm 0.16$}
& $0.98 \pm 0.16$
& $0.96 \pm 0.15$
& $2.27 \pm 0.29$
& $2.90 \pm 0.93$
& $2.87 \pm 0.72$
& \best{$1.21 \pm 0.24$}
& $1.25 \pm 0.21$
& $1.23 \pm 0.21$
& $-0.94 \pm 1.07$
& $-1.95 \pm 1.29$
& $-1.80 \pm 0.94$
& \best{$0.50 \pm 0.14$}
& $0.46 \pm 0.19$
& $0.48 \pm 0.17$
& $1.09 \pm 0.73$
& $1.68 \pm 0.92$
& $1.55 \pm 0.74$
& \best{$0.27 \pm 0.12$}
& $0.30 \pm 0.15$
& $0.29 \pm 0.14$ \\

\textbf{Cluster 3}
& $3.08 \pm 0.54$
& $3.04 \pm 0.28$
& $2.71 \pm 0.34$
& \best{$2.63 \pm 0.56$}
& $2.65 \pm 0.50$
& $2.76 \pm 0.61$
& $4.26 \pm 0.98$
& $4.27 \pm 0.59$
& $3.95 \pm 0.64$
& \best{$3.52 \pm 0.88$}
& \best{$3.52 \pm 0.78$}
& $3.64 \pm 0.81$
& $0.34 \pm 0.09$
& $0.31 \pm 0.18$
& $0.42 \pm 0.13$
& \best{$0.53 \pm 0.18$}
& \best{$0.53 \pm 0.17$}
& $0.49 \pm 0.22$
& $0.38 \pm 0.06$
& $0.40 \pm 0.15$
& $0.35 \pm 0.13$
& \best{$0.29 \pm 0.14$}
& \best{$0.29 \pm 0.13$}
& $0.31 \pm 0.17$ \\

\textbf{Cluster 4}
& $2.11 \pm 0.26$
& $1.55 \pm 0.25$
& \best{$1.45 \pm 0.32$}
& \best{$1.45 \pm 0.31$}
& $1.52 \pm 0.30$
& $1.48 \pm 0.34$
& $2.49 \pm 0.37$
& $1.90 \pm 0.39$
& $1.87 \pm 0.46$
& \best{$1.80 \pm 0.51$}
& $1.87 \pm 0.43$
& $1.81 \pm 0.47$
& $0.07 \pm 0.27$
& $0.46 \pm 0.16$
& $0.48 \pm 0.19$
& \best{$0.54 \pm 0.13$}
& $0.49 \pm 0.17$
& $0.52 \pm 0.17$
& $0.44 \pm 0.15$
& $0.27 \pm 0.13$
& $0.26 \pm 0.14$
& \best{$0.24 \pm 0.11$}
& $0.26 \pm 0.13$
& $0.25 \pm 0.13$ \\

\textbf{Cluster 5}
& $1.59 \pm 0.16$
& $1.21 \pm 0.19$
& $1.10 \pm 0.18$
& $1.04 \pm 0.20$
& $1.04 \pm 0.21$
& \best{$1.00 \pm 0.23$}
& $1.96 \pm 0.17$
& $1.71 \pm 0.29$
& $1.47 \pm 0.34$
& $1.27 \pm 0.28$
& $1.29 \pm 0.26$
& \best{$1.26 \pm 0.29$}
& $-0.31 \pm 0.44$
& $-0.04 \pm 0.55$
& $0.31 \pm 0.11$
& \best{$0.49 \pm 0.11$}
& $0.46 \pm 0.13$
& \best{$0.49 \pm 0.14$}
& $0.62 \pm 0.33$
& $0.51 \pm 0.35$
& $0.31 \pm 0.09$
& \best{$0.24 \pm 0.10$}
& $0.25 \pm 0.11$
& \best{$0.24 \pm 0.11$} \\

\textbf{Cluster 6}
& $1.48 \pm 0.11$
& $1.65 \pm 0.23$
& $1.38 \pm 0.30$
& $1.40 \pm 0.19$
& \best{$1.30 \pm 0.25$}
& $1.38 \pm 0.24$
& $1.94 \pm 0.29$
& $2.29 \pm 0.36$
& $2.40 \pm 0.52$
& $1.76 \pm 0.37$
& \best{$1.64 \pm 0.37$}
& $1.74 \pm 0.33$
& $0.31 \pm 0.27$
& $0.10 \pm 0.21$
& $0.01 \pm 0.32$
& $0.48 \pm 0.11$
& \best{$0.54 \pm 0.15$}
& $0.47 \pm 0.19$
& $0.38 \pm 0.17$
& $0.52 \pm 0.20$
& $0.54 \pm 0.17$
& $0.30 \pm 0.12$
& \best{$0.27 \pm 0.13$}
& $0.31 \pm 0.16$ \\

\textbf{Cluster 7}
& $2.24 \pm 0.04$
& $1.69 \pm 0.30$
& $1.29 \pm 0.28$
& $1.28 \pm 0.20$
& $1.28 \pm 0.21$
& \best{$1.26 \pm 0.24$}
& $2.57 \pm 0.09$
& $2.25 \pm 0.39$
& $1.68 \pm 0.40$
& $1.55 \pm 0.33$
& $1.55 \pm 0.31$
& \best{$1.53 \pm 0.33$}
& $-0.46 \pm 0.54$
& $-0.14 \pm 0.67$
& $0.42 \pm 0.18$
& \best{$0.52 \pm 0.10$}
& $0.51 \pm 0.14$
& \best{$0.52 \pm 0.15$}
& $0.71 \pm 0.37$
& $0.58 \pm 0.42$
& $0.29 \pm 0.14$
& \best{$0.24 \pm 0.10$}
& $0.25 \pm 0.11$
& $0.25 \pm 0.12$ \\

\textbf{Cluster 8}
& $1.26 \pm 0.13$
& $0.97 \pm 0.12$
& \best{$0.88 \pm 0.17$}
& $0.91 \pm 0.15$
& $0.93 \pm 0.17$
& $0.95 \pm 0.18$
& $1.68 \pm 0.16$
& $1.39 \pm 0.23$
& \best{$1.25 \pm 0.31$}
& $1.31 \pm 0.31$
& $1.34 \pm 0.32$
& $1.36 \pm 0.31$
& $0.21 \pm 0.44$
& $0.50 \pm 0.22$
& \best{$0.62 \pm 0.13$}
& $0.57 \pm 0.15$
& $0.54 \pm 0.17$
& $0.52 \pm 0.20$
& $0.54 \pm 0.34$
& $0.34 \pm 0.18$
& \best{$0.26 \pm 0.11$}
& $0.30 \pm 0.13$
& $0.31 \pm 0.15$
& $0.33 \pm 0.17$ \\

\textbf{Cluster 9}
& $2.68 \pm 0.81$
& $3.18 \pm 0.63$
& $2.99 \pm 0.78$
& $2.86 \pm 0.85$
& \best{$2.54 \pm 0.76$}
& $2.56 \pm 0.79$
& $3.78 \pm 1.33$
& $4.59 \pm 0.99$
& $4.54 \pm 1.08$
& $3.83 \pm 1.25$
& \best{$3.66 \pm 1.11$}
& \best{$3.66 \pm 1.16$}
& \best{$0.59 \pm 0.07$}
& $0.35 \pm 0.19$
& $0.39 \pm 0.08$
& $0.56 \pm 0.15$
& \best{$0.59 \pm 0.15$}
& \best{$0.59 \pm 0.16$}
& \best{$0.28 \pm 0.07$}
& $0.44 \pm 0.17$
& $0.41 \pm 0.09$
& $0.31 \pm 0.12$
& $0.29 \pm 0.13$
& \best{$0.28 \pm 0.13$} \\

\textbf{Cluster 10}
& $1.35 \pm 0.12$
& $1.29 \pm 0.18$
& $1.15 \pm 0.18$
& \best{$1.03 \pm 0.29$}
& $1.08 \pm 0.24$
& $1.06 \pm 0.21$
& $1.65 \pm 0.23$
& $1.63 \pm 0.13$
& $1.51 \pm 0.19$
& \best{$1.26 \pm 0.37$}
& $1.31 \pm 0.29$
& $1.28 \pm 0.26$
& $0.14 \pm 0.23$
& $0.11 \pm 0.35$
& $0.24 \pm 0.31$
& \best{$0.52 \pm 0.16$}
& $0.47 \pm 0.18$
& $0.49 \pm 0.19$
& $0.39 \pm 0.16$
& $0.41 \pm 0.21$
& $0.34 \pm 0.14$
& \best{$0.23 \pm 0.12$}
& $0.25 \pm 0.13$
& $0.24 \pm 0.12$ \\

\textbf{Cluster 11}
& $1.83 \pm 0.19$
& $1.95 \pm 0.30$
& $1.72 \pm 0.47$
& $1.65 \pm 0.42$
& $1.65 \pm 0.43$
& \best{$1.63 \pm 0.41$}
& $2.53 \pm 0.49$
& $2.98 \pm 0.66$
& $2.66 \pm 0.82$
& $2.46 \pm 0.74$
& \best{$2.43 \pm 0.68$}
& $2.44 \pm 0.65$
& $0.63 \pm 0.09$
& $0.49 \pm 0.11$
& $0.61 \pm 0.08$
& \best{$0.66 \pm 0.11$}
& $0.65 \pm 0.14$
& $0.65 \pm 0.13$
& $0.24 \pm 0.08$
& $0.32 \pm 0.09$
& $0.25 \pm 0.07$
& \best{$0.23 \pm 0.09$}
& \best{$0.23 \pm 0.11$}
& \best{$0.23 \pm 0.11$} \\

\textbf{Cluster 12}
& $1.38 \pm 0.20$
& $1.52 \pm 0.41$
& $1.33 \pm 0.40$
& $1.04 \pm 0.22$
& \best{$1.01 \pm 0.21$}
& $1.02 \pm 0.19$
& $1.69 \pm 0.19$
& $2.45 \pm 0.89$
& $2.17 \pm 0.77$
& $1.23 \pm 0.30$
& \best{$1.21 \pm 0.28$}
& $1.22 \pm 0.23$
& $-0.08 \pm 0.45$
& $-1.73 \pm 2.26$
& $-1.08 \pm 1.65$
& $0.47 \pm 0.16$
& \best{$0.48 \pm 0.15$}
& $0.46 \pm 0.18$
& $0.52 \pm 0.31$
& $1.44 \pm 1.30$
& $1.09 \pm 0.94$
& \best{$0.25 \pm 0.12$}
& \best{$0.25 \pm 0.12$}
& \best{$0.25 \pm 0.13$} \\

\textbf{Cluster 13}
& $3.02 \pm 0.46$
& $2.60 \pm 0.27$
& $2.36 \pm 0.28$
& $2.31 \pm 0.45$
& \best{$2.30 \pm 0.43$}
& $2.37 \pm 0.40$
& $3.62 \pm 0.79$
& $3.64 \pm 0.60$
& $3.41 \pm 0.61$
& \best{$3.08 \pm 0.76$}
& $3.14 \pm 0.64$
& $3.30 \pm 0.60$
& $0.46 \pm 0.05$
& $0.44 \pm 0.11$
& $0.51 \pm 0.08$
& \best{$0.60 \pm 0.12$}
& $0.57 \pm 0.15$
& $0.53 \pm 0.14$
& $0.32 \pm 0.08$
& $0.33 \pm 0.10$
& $0.29 \pm 0.08$
& \best{$0.24 \pm 0.10$}
& $0.26 \pm 0.12$
& $0.28 \pm 0.12$ \\

\bottomrule
\end{tabular}%
}

\vspace{2mm}

\begin{minipage}{\linewidth}
\footnotesize
\textit{Note:} Results are reported as mean $\pm$ standard deviation
across forward-chaining evaluation folds.
\GXGB{}, \GED{}, and \GBERT{} denote globally trained XGBoost,
Encoder--Decoder, and adapted BERT4NILM models, respectively.
\MXGB{}, \MED{}, and \MBERT{} denote their corresponding
MoCE-based counterparts.
Shaded cells indicate the lowest MAE, RMSE, and NDE,
and the highest $R^2$ for each GeoCluster.
Tied mean scores at the reported precision are highlighted equally.
\end{minipage}

\end{table}
\pagebreak
\bibliography{references}

@article{koolen2023flexibility,
  title={Flexibility requirements and the role of storage in future European power systems},
  author={Koolen, Derck and DE, FELICE Matteo and Busch, Sebastian and others},
  year={2023},
  publisher={Publications Office of the European Union}
}

@article{schoniger2024potential,
  title={The potential of decentral heat pumps as flexibility option for decarbonised energy systems},
  author={Sch{\"o}niger, Franziska and Mascherbauer, Philipp and Resch, Gustav and Kranzl, Lukas and Haas, Reinhard},
  journal={Energy Efficiency},
  volume={17},
  number={4},
  pages={26},
  year={2024},
  publisher={Springer}
}

@article{massidda2026beyond,
  title={Beyond labels: Bayesian and causal heat pump disaggregation from unlabeled smart meter data},
  author={Massidda, Luca and Marrocu, Marino},
  journal={Applied Energy},
  volume={412},
  pages={127684},
  year={2026},
  publisher={Elsevier}
}

@article{di2020analysis,
  title={‘Analysis of directives, policies, measures and regulation relevant for the active building EPC concept and business models},
  author={Di Somma, M and Caliano, M and Cancro, C and Vanschoenwinkel, G Rossi J and Delnooz, A and Vanstraelen, L and Neyestani, N and Costa, JM and Santos, R and Kassler, P and others},
  journal={EU H2020 AmBIENCe Consortium, Tech. Rep},
  year={2020}
}

@inproceedings{kelly2015neural,
  title={Neural nilm: Deep neural networks applied to energy disaggregation},
  author={Kelly, Jack and Knottenbelt, William},
  booktitle={Proceedings of the 2nd ACM international conference on embedded systems for energy-efficient built environments},
  pages={55--64},
  year={2015}
}

@inproceedings{lien2023advances,
  title={Advances in machine-learning based disaggregation of building heating loads: a review},
  author={Lien, Synne Krekling and Najafi, Behzad and Rajasekharan, Jayaprakash},
  booktitle={Energy Informatics Academy Conference},
  pages={179--201},
  year={2023},
  organization={Springer}
}

@article{silva2024review,
  title={A Review of NILM Applications with Machine Learning Approaches.},
  author={Silva, Maheesha Dhashantha and Liu, Qi},
  journal={Computers, Materials \& Continua},
  volume={79},
  year={2024}
}

@article{falkner2016paris,
  title={The Paris Agreement and the new logic of international climate politics},
  author={Falkner, Robert},
  journal={International Affairs},
  volume={92},
  pages={1107--1125},
  year={2016}
}

@article{zhang2023novel,
  title={A novel non-intrusive load monitoring method based on ResNet-seq2seq networks for energy disaggregation of distributed energy resources integrated with residential houses},
  author={Zhang, Yuanshi and Qian, Wenyan and Ye, Yujian and Li, Yang and Tang, Yi and Long, Yu and Duan, Meimei},
  journal={Applied Energy},
  volume={349},
  pages={121703},
  year={2023}
}

@article{makonin2016electricity,
  title={Electricity, water, and natural gas consumption of a residential house in Canada from 2012 to 2014},
  author={Makonin, Stephen and Ellert, Bradley and Baji{\'c}, Ivan V and Popowich, Fred},
  journal={Scientific data},
  volume={3},
  pages={160037},
  year={2016}
}

@article{gao2024toward,
  title={Toward intelligent demand-side energy management via substation-level flexible load disaggregation},
  author={Gao, Ang and Zheng, Jianyong and Mei, Fei and Liu, Yu},
  journal={Applied Energy},
  volume={367},
  pages={123361},
  year={2024}
}

@article{toro2023net,
  title={Net load disaggregation at secondary substation level},
  author={Toro-C{\'a}rdenas, Mateo and Moreira, In{\^e}s and Morais, Hugo and Carvalho, Pedro MS and Ferreira, Luis AFM},
  journal={Renewable energy},
  volume={207},
  pages={765--771},
  year={2023}
}

@article{lin2022energy,
  title={An energy performance assessment method for district heating substations based on energy disaggregation},
  author={Lin, Xinyi and Tian, Zhe and Lu, Yakai and Niu, Jide and Cao, Yaqi},
  journal={Energy and Buildings},
  volume={255},
  pages={111615},
  year={2022}
}

@article{franco2023aggregated,
  title={Aggregated functional data model applied on clustering and disaggregation of UK electrical load profiles},
  author={Franco, Gabriel and PE de Souza, Camila and Garcia, Nancy L},
  journal={Journal of the Royal Statistical Society Series C: Applied Statistics},
  volume={72},
  pages={48--75},
  year={2023},
}

@article{curcio2026load,
  title={Load disaggregation based on supervised learning algorithms for energy consumption pattern recognition in residential buildings},
  author={Curcio, Giovanni Maria and Montuori, Lina and Di Somma, Marialaura and Alc{\'a}zar-Ortega, Manuel and Bianco, Nicola},
  journal={Energy and Buildings},
  pages={117207},
  year={2026},
}

@inproceedings{martins2018application,
  title={Application of a deep learning generative model to load disaggregation for industrial machinery power consumption monitoring},
  author={Martins, Pedro BM and Gomes, Jos{\'e} GRC and Nascimento, Vagner B and de Freitas, Antonio R},
  booktitle={2018 IEEE international conference on communications, control, and computing technologies for smart grids (SmartGridComm)},
  pages={1--6},
  year={2018}
}

@article{najafi2020machine,
  title={Machine learning based disaggregation of air-conditioning loads using smart meter data},
  author={Najafi, Behzad and Di Narzo, Luca and Rinaldi, Fabio and Arghandeh, Reza},
  journal={IET Generation, Transmission \& Distribution},
  volume={14},
  pages={4755--4762},
  year={2020},
}

@article{rafiq2024review,
  title={A review of current methods and challenges of advanced deep learning-based non-intrusive load monitoring (NILM) in residential context},
  author={Rafiq, Hasan and Manandhar, Prajowal and Rodriguez-Ubinas, Edwin and Qureshi, Omer Ahmed and Palpanas, Themis},
  journal={Energy and Buildings},
  volume={305},
  pages={113890},
  year={2024}
}

@article{lindberg2017impact,
  title={Impact of Zero Energy Buildings on the Power System},
  author={Lindberg, Karen Byskov},
  journal={Philosophiae Doctor thesis, Department of Electric Power Engineering, NTNU, Trondheim},
  year={2017}
}

@article{murray2017electrical,
  title={An electrical load measurements dataset of United Kingdom households from a two-year longitudinal study},
  author={Murray, David and Stankovic, Lina and Stankovic, Vladimir},
  journal={Scientific data},
  volume={4},
  pages={160122},
  year={2017}
}

@inproceedings{filip2011blued,
  title={Blued: A fully labeled public dataset for event-based nonintrusive load monitoring research},
  author={Filip, Adrian and others},
  booktitle={2nd workshop on data mining applications in sustainability (SustKDD)},
  volume={2012},
  pages={5},
  year={2011}
}

@inproceedings{kolter2011redd,
  title={REDD: A public data set for energy disaggregation research},
  author={Kolter, J Zico and Johnson, Matthew J},
  booktitle={Workshop on data mining applications in sustainability (SIGKDD), San Diego, CA},
  volume={25},
  number={Citeseer},
  pages={59--62},
  year={2011}
}

@article{kelly2015uk,
  title={The UK-DALE dataset, domestic appliance-level electricity demand and whole-house demand from five UK homes},
  author={Kelly, Jack and Knottenbelt, William},
  journal={Scientific data},
  volume={2},
  number={1},
  pages={1--14},
  year={2015}
}

@article{sutskever2014sequence,
  title={Sequence to sequence learning with neural networks},
  author={Sutskever, Ilya and Vinyals, Oriol and Le, Quoc V},
  journal={Advances in neural information processing systems},
  volume={27},
  year={2014}
}

@article{wen2023time,
  title={Time series prediction based on LSTM-attention-LSTM model},
  author={Wen, Xianyun and Li, Weibang},
  journal={IEEE access},
  volume={11},
  pages={48322--48331},
  year={2023}
}

@inproceedings{chen2016xgboost,
  title={Xgboost: A scalable tree boosting system},
  author={Chen, Tianqi and Guestrin, Carlos},
  booktitle={Proceedings of the 22nd ACM SIGKDD international conference on knowledge discovery and data mining},
  pages={785--794},
  year={2016}
}

@article{kotsiantis2007supervised,
  title={Supervised machine learning: A review of classification techniques},
  author={Kotsiantis, Sotiris B and Zaharakis, Ioannis and Pintelas, P and others},
  journal={Emerging artificial intelligence applications in computer engineering},
  volume={160},
  pages={3--24},
  year={2007}
}

@article{terry2023heat,
  title={How do heat demand and energy consumption change when households transition from gas boilers to heat pumps in the UK},
  author={Terry, Nicola and Galvin, Ray},
  journal={Energy and Buildings},
  volume={292},
  pages={113183},
  year={2023}
}

@article{wood2025generalized,
  title={Generalized additive models},
  author={Wood, Simon N},
  journal={Annual Review of Statistics and Its Application},
  volume={12},
  pages={497--526},
  year={2025}
}

@article{khamma2020generalized,
  title={Generalized additive models: An efficient method for short-term energy prediction in office buildings},
  author={Khamma, Thulasi Ram and Zhang, Yuming and Guerrier, St{\'e}phane and Boubekri, Mohamed},
  journal={Energy},
  volume={213},
  pages={118834},
  year={2020}
}

@article{liao2005clustering,
  title={Clustering of time series data—a survey},
  author={Liao, T Warren},
  journal={Pattern recognition},
  volume={38},
  pages={1857--1874},
  year={2005}
}

@article{hofmann2001unsupervised,
  title={Unsupervised learning by probabilistic latent semantic analysis},
  author={Hofmann, Thomas},
  journal={Machine learning},
  volume={42},
  pages={177--196},
  year={2001}
}

@software{krien_uwe_2025_15181364,
  author       = {Krien, Uwe and
                  Schönfeldt, Patrik and
                  Schachler, Birgit and
                  Zimmermann, Joris and
                  Launer, Jann and
                  Witte, Francesco and
                  Maurer, Florian and
                  Ceruti, Amedeo and
                  Möller, Caroline and
                  Gering, Marie-Claire and
                  gplssm and
                  Becker, Gregor and
                  Birk, Sascha and
                  Bosch, Stephen and
                  henhuy},
  title        = {oemof/demandlib: v0.2.2},
  month        = apr,
  year         = 2025,
  publisher    = {Zenodo},
  version      = {v0.2.2},
  doi          = {10.5281/zenodo.15181364},
  url          = {https://doi.org/10.5281/zenodo.15181364}
}

@article{ruhnau2019time,
  title={Time series of heat demand and heat pump efficiency for energy system modeling},
  author={Ruhnau, Oliver and Hirth, Lion and Praktiknjo, Aaron},
  journal={Scientific data},
  volume={6},
  pages={189},
  year={2019}
}

@article{dash2022electric,
  title={Electric energy disaggregation via non-intrusive load monitoring: A state-of-the-art systematic review},
  author={Dash, Suryalok and Sahoo, NC},
  journal={Electric Power Systems Research},
  volume={213},
  pages={108673},
  year={2022}
}

@article{hart1992nonintrusive,
  title={Nonintrusive appliance load monitoring},
  author={Hart, George W},
  journal={Proceedings of the IEEE},
  volume={80},
  pages={1870--1891},
  year={1992}
}

@article{omer2008ground,
  title={Ground-source heat pumps systems and applications},
  author={Omer, Abdeen Mustafa},
  journal={Renewable and sustainable energy reviews},
  volume={12},
  pages={344--371},
  year={2008}
}

@article{chua2010advances,
  title={Advances in heat pump systems: A review},
  author={Chua, Kian J and Chou, Siaw K and Yang, WM},
  journal={Applied energy},
  volume={87},
  pages={3611--3624},
  year={2010}
}

@article{love2017addition,
  title={The addition of heat pump electricity load profiles to GB electricity demand: Evidence from a heat pump field trial},
  author={Love, Jenny and Smith, Andrew ZP and Watson, Stephen and Oikonomou, Eleni and Summerfield, Alex and Gleeson, Colin and Biddulph, Phillip and Chiu, Lai Fong and Wingfield, Jez and Martin, Chris and others},
  journal={Applied Energy},
  volume={204},
  pages={332--342},
  year={2017},
  publisher={Elsevier}
}

@article{blum2011techno,
  title={Techno-economic and spatial analysis of vertical ground source heat pump systems in Germany},
  author={Blum, Philipp and Campillo, Gisela and K{\"o}lbel, Thomas},
  journal={Energy},
  volume={36},
  pages={3002--3011},
  year={2011}
}

@techreport{JRC2024AustriaHeatPump,
  author      = {{European Commission, Joint Research Centre}},
  title       = {Austria: Status of the Heat Pump Market},
  institution = {European Commission},
  year        = {2024},
  number      = {JRC137131},
  type        = {Country Fiche}
}

@techreport{JRC2026AustriaHeatPump,
  author      = {{European Commission, Joint Research Centre}},
  title       = {Austria: Status of the Heat Pump Market},
  institution = {European Commission},
  year        = {2026},
  number      = {JRC145752},
  type        = {Country Fiche},
  note        = {Austria country section, pp. 1--6}
}

@inproceedings{yue2020bert4nilm,
  title={Bert4nilm: A bidirectional transformer model for non-intrusive load monitoring},
  author={Yue, Zhenrui and Witzig, Camilo Requena and Jorde, Daniel and Jacobsen, Hans-Arno},
  booktitle={Proceedings of the 5th international workshop on non-intrusive load monitoring},
  pages={89--93},
  year={2020}
}

@article{anselin1995local,
  title={Local indicators of spatial association—LISA},
  author={Anselin, Luc},
  journal={Geographical analysis},
  volume={27},
  pages={93--115},
  year={1995}
}

@article{protopapadaki2017heat,
  title={Heat pump and PV impact on residential low-voltage distribution grids as a function of building and district properties},
  author={Protopapadaki, Christina and Saelens, Dirk},
  journal={Applied Energy},
  volume={192},
  pages={268--281},
  year={2017}
}

@article{staffell2012review,
  title={A review of domestic heat pumps},
  author={Staffell, Iain and Brett, Dan and Brandon, Nigel and Hawkes, Adam},
  journal={Energy \& Environmental Science},
  volume={5},
  pages={9291--9306},
  year={2012},
}

@article{haupt2026assessing,
  title={Assessing grid-oriented flexibility of heat pumps in cold periods: Evidence from 761 residential heat pumps in Southern Germany},
  author={Haupt, Thomas and Male, Markus and Mohapatra, Anurag and Hamacher, Thomas},
  journal={Energy},
  pages={141730},
  year={2026},
  publisher={Elsevier}
}

@article{thormann2020evaluation,
  title={Evaluation of grid capacities for integrating future E-mobility and heat pumps into low-voltage grids},
  author={Thormann, Bernd and Kienberger, Thomas},
  journal={Energies},
  volume={13},
  number={19},
  pages={5083},
  year={2020}
}

@article{damianakis2025grid,
  title={Grid impact of photovoltaics, electric vehicles and heat pumps on distribution grids—An overview},
  author={Damianakis, Nikolaos and Mouli, Gautham Ram Chandra and Bauer, Pavol},
  journal={Applied Energy},
  volume={380},
  pages={125000},
  year={2025},
  publisher={Elsevier}
}

@article{damianakis2023assessing,
  title={Assessing the grid impact of Electric Vehicles, Heat Pumps \& PV generation in Dutch LV distribution grids},
  author={Damianakis, Nikolaos and Mouli, Gautham Ram Chandra and Bauer, Pavol and Yu, Yunhe},
  journal={Applied Energy},
  volume={352},
  pages={121878},
  year={2023}
}

@article{gupta2021spatial,
  title={Spatial analysis of distribution grid capacity and costs to enable massive deployment of PV, electric mobility and electric heating},
  author={Gupta, Ruchi and Pena-Bello, Alejandro and Streicher, Kai Nino and Roduner, Cattia and Farhat, Yamshid and Th{\"o}ni, David and Patel, Martin Kumar and Parra, David},
  journal={Applied Energy},
  volume={287},
  pages={116504},
  year={2021}
}

@article{heidenthaler2022building,
  title={Building stock characteristics of residential buildings in Salzburg, Austria based on a structured analysis of energy performance certificates},
  author={Heidenthaler, Daniel and Leeb, Markus and Reindl, Patricia and Kranzl, Lukas and Bednar, Thomas and Moltinger, Michael},
  journal={Energy and Buildings},
  volume={273},
  pages={112401},
  year={2022}
}

\end{document}